\documentclass[letterpaper]{article} 
\usepackage{aaai2027}  
\usepackage[hyphens]{url}  
\usepackage{graphicx} 
\usepackage{natbib}  
\usepackage{caption} 
\usepackage{booktabs}
\usepackage{multirow}
\usepackage{amsmath}
\usepackage{amssymb}
\usepackage{dsfont} 
\usepackage{algorithm}
\usepackage{algorithmic}

\newcommand{\revised}[1]{\textcolor{black}{#1}}
\newcommand{\changed}[1]{\textcolor{black}{#1}}

\title{Diagnosing and Mitigating Uneven Response-Space Recovery in Yeast Gene-Deletion Phenotype Prediction}

\author{
    Zheng Zheng\textsuperscript{\rm 1},
    Yuwei Miao\textsuperscript{\rm 1},
    Jingquan Yan\textsuperscript{\rm 1},
    Hehuan Ma\textsuperscript{\rm 1},
    Yuzhi Guo\textsuperscript{\rm 2},
    Siyuan Zhang\textsuperscript{\rm 3},
    Lin Xu\textsuperscript{\rm 3},
    Junzhou Huang\textsuperscript{\rm 1}\thanks{Corresponding author: Junzhou Huang: jzhuang@uta.edu}
}
\affiliations{
    \textsuperscript{\rm 1}University of Texas at Arlington, Arlington, TX, USA\\
    \textsuperscript{\rm 2}Kent State University, Kent, OH, USA\\
    \textsuperscript{\rm 3}UT Southwestern Medical Center, Dallas, TX, USA
}

\begin{document}
\maketitle

\begin{abstract}
    Predicting the condition-specific phenotypic effects of gene deletions in yeast is a central task in functional genomics for characterizing gene function and prioritizing unmeasured perturbations. However, these prediction tasks are commonly formulated as regression problems and optimized and evaluated using sample-averaged objectives and metrics. Such averaging can place greater emphasis on densely populated response regions while obscuring systematic prediction failures in sparsely observed but potentially informative portions of the response range. We study this problem across ten yeast phenotype datasets, multiple sequence-derived gene representations, and several predictive architectures, and find that favorable aggregate performance consistently coexists with substantially poorer recovery in few-shot response regions. We introduce Response-Space Error-Adaptive Reweighting (RSER), which allocates baseline optimization effort according to numerical response-space coverage and dynamically adapts regional weights using a smoothed response-conditioned residual profile. Across the evaluated datasets, predictive backbones, and sequence-derived representations, RSER consistently improves prediction in under-recovered few-shot response regions. We further show that these improvements extend to biologically meaningful sparse responses. \revised{Code is available at \url{https://github.com/uta-smile/RSER}.}
    \end{abstract}


\section{Introduction}

\begin{figure*}[t]
\centering
\includegraphics[width=\textwidth]{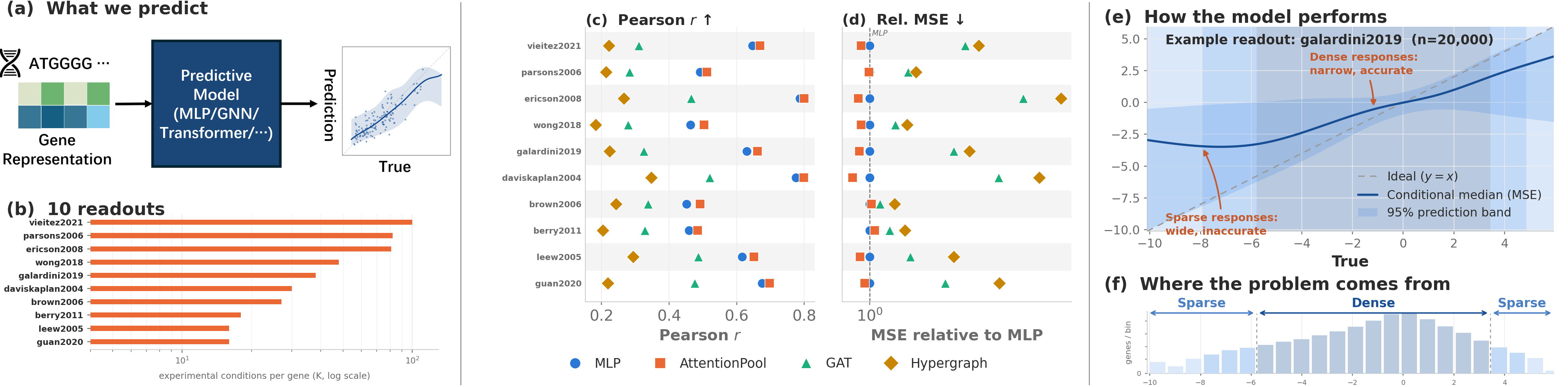}
\caption{
Overview of random split gene deletion growth phenotype prediction and response-range imbalance across ten
yeast datasets
\citep{Vieitez2021,Parsons2006,Ericson2008,Wong2018,Galardini2019,
DavisKaplan2004,Brown2006,Berry2011,LeeW2005,Guan2020}.
\textbf{a}, A gene representation is mapped to a condition-specific quantitative growth phenotype
using a regression model.
\textbf{b}, Summary of the ten datasets; \(K\) denotes the number of experimental conditions per
gene (log scale).
\textbf{c}, Pearson correlation achieved by four representative prediction models on each dataset.
\textbf{d}, Corresponding mean squared error relative to the MLP baseline.
\textbf{e}, Response-conditioned prediction behavior on \citet{Galardini2019}. The solid curve denotes the
conditional median prediction, the shaded region denotes the 95\% prediction band, and the dashed
line denotes ideal prediction. Predictions are more accurate and concentrated in the densely
populated central range but become less accurate and more uncertain toward sparse responses.
\textbf{f}, Empirical response distribution of \citet{Galardini2019}, showing the transition from dense central
regions to sparsely populated extremes. Together, the results show that favorable aggregate
performance can coexist with substantial prediction errors in sparse response ranges.
}
\label{fig:overview}
\end{figure*}

Understanding how genes contribute to biological function is a longstanding goal of functional 
genomics. \textit{Saccharomyces cerevisiae}, the first eukaryote with a completely sequenced 
genome, provides a particularly valuable system for studying gene function because of its 
tractable genetics, extensive functional annotation, large-scale experimental resources, and 
importance in industrial biotechnology \citep{goffeau1996life,paddon2013high,ro2006production}. 
A direct way to investigate gene function is through controlled genetic perturbation. 
In particular, deleting a gene creates a loss-of-function intervention, and the resulting 
growth phenotype provides evidence about the biological processes in which that gene participates.
Systematic gene-deletion collections in yeast have enabled this strategy at genome scale, 
generating extensive growth phenotype profiles of deletion strains across diverse chemical, 
environmental, and genetic conditions. Predicting these phenotypes can be formulated as a continuous regression task in which a representation of a deleted gene is used to predict the quantitative growth phenotype
of the resulting deletion strain under a specified experimental condition.
However, experimentally measuring the growth phenotype of every gene-deletion strain across the
full range of conditions remains prohibitively costly and infeasible. Computational and machine 
learning methods are therefore increasingly important for predicting \revised{growth phenotypes of
unmeasured gene-condition combinations} from sequence-derived features, functional annotations,
interaction networks, and learned gene representations\revised{.}

Despite their different biological interpretations, these prediction tasks are commonly formulated
as continuous regression and evaluated using aggregate metrics such as mean squared error, \(R^2\),
Pearson correlation, and Spearman correlation
\revised{\citep{agarwal2020xpresso,avsec2021enformer,dallago2021flip,
notin2023proteingym,yan2026genepheno,miao2025gobert,zheng2026haf}}.
However, the underlying response distributions are often highly non-uniform, 
with most observations concentrated around neutral or small-magnitude responses 
and relatively few occupying large-magnitude or condition-specific regions
\citep{hillenmeyer2008chemical,costanzo2016global}.
Under sample-averaged training objectives such as mean squared error, regions 
containing more observations contribute proportionally more to model optimization.
Global evaluation metrics can likewise obscure region-specific errors by summarizing 
performance over the empirical response distribution as a whole. Consequently, a model 
may achieve favorable overall performance by accurately fitting the densely populated 
central range while remaining inaccurate in sparsely sampled portions of the response space.
These less populated regions might nevertheless contain informative signals about gene function, 
pathway organization, and context-specific functional dependencies.

In imbalance regression, a broad family of imbalanced regression methods has been developed
to address the uneven influence of response regions under non-uniform target distributions. 
Distribution-based methods use label smoothing, density estimation, or probabilistic 
reformulation to reduce the dominance of frequent targets
\citep{yang2021dir,steininger2021denseweight,ren2022balanced},
whereas utility-based methods use relevance functions or resampling to emphasize responses considered
important\citep{torgo2007utility,torgo2013smoter,ribeiro2020}.
These methods provide different principles for changing the importance of individual observations,
primarily according to target frequency or predefined relevance. By contrast, the continuous response
range itself has received less attention as the unit over which learning effort is allocated.

Under a unified random-split setting, we study ten publicly available yeast
gene-deletion growth phenotype datasets, each accessible through the resources
provided by its original publication
\citep{Vieitez2021,Parsons2006,Ericson2008,Wong2018,Galardini2019,
DavisKaplan2004,Brown2006,Berry2011,LeeW2005,Guan2020},
and evaluate four representative prediction models using both conventional
aggregate metrics and response-conditioned analyses across regions with
different sample densities (Figure~\ref{fig:overview}).
Our analysis shows that favorable aggregate performance can conceal substantial
errors in sparsely populated response ranges and that this pattern persists
across datasets, gene representations, and prediction models.
Guided by this finding, we propose Response-Space Error-Adaptive Reweighting
(RSER), a training objective designed to mitigate response-range imbalance.
RSER reallocates learning effort across the response axis while adapting to
regional prediction difficulty during training. Extensive experiments across
datasets and model architectures show that RSER improves sparse-range recovery
while making the associated aggregate-performance trade-off explicit.
Biological enrichment analysis further shows that these sparsely represented
responses can correspond to functionally coherent gene groups and that RSER
improves prediction for such biologically meaningful sparse responses.
\section{Related Work}
\label{sec:related_work}

\paragraph{Gene representations for yeast gene-deletion growth phenotype prediction.}
Predicting the growth phenotype of a yeast gene-deletion strain under a specified experimental
condition requires a representation that captures functionally relevant properties of the deleted
gene. Previous studies have represented yeast genes using sequence-derived features, functional
annotations, interaction networks, and learned embeddings to predict deletion effects,
condition-specific growth, genetic interactions, and related functional phenotypes
\citep{mehdi2021abundance,ding2023crmnet,chao2025shorkie,
rodriguezlopez2023broad,khaiwal2025prediction,
madhukar2015prediction,zubek2015multilevel}.
More recently, large-scale biological sequence models have provided transferable representations
that can be adapted to gene-function and quantitative phenotype prediction
\citep{lin2023esm2,avsec2021enformer,agarwal2020xpresso,
dallago2021flip,notin2023proteingym}.
In gene-deletion growth prediction, these representations are mapped to condition-specific
continuous growth responses, and predictive performance is commonly summarized using aggregate
measures such as MSE, \(R^2\), Pearson correlation, and Spearman correlation. Although these
metrics characterize overall predictive utility, they do not reveal whether prediction errors
vary across the growth-response range. A model may therefore achieve favorable aggregate
performance while recovering densely populated growth responses substantially better than
sparsely observed growth defects or advantages.

\paragraph{Deep imbalanced regression.}
Deep imbalanced regression considers continuous prediction problems in which the target distribution
is highly uneven. One line of work addresses this imbalance through the empirical target distribution.
LDS and FDS smooth neighboring label and feature distributions to reduce local distributional
irregularities, density-based weighting increases the contribution of infrequent targets, and
Balanced MSE reformulates the regression objective with respect to a balanced target distribution
\citep{yang2021dir,steininger2021denseweight,ren2022balanced}.
A complementary line of work defines importance through task-specific utility rather than frequency
alone. Relevance functions identify target regions of interest, SMOTER increases their representation
through synthetic resampling, and SERA summarizes or optimizes prediction error across relevance
levels
\citep{torgo2007utility,torgo2013smoter,ribeiro2020}.
Together, these methods show that learning importance can be determined either from the observed
target distribution or from a prespecified notion of relevance. In our experiments, MSE, LDS, and
SERA represent conventional sample-averaged, distribution-based, and utility-based objectives,
respectively.
\section{Method}
\label{sec:method}

\subsection{Problem setting.}
We study continuous growth phenotype prediction on ten yeast datasets
\citep{Vieitez2021,Parsons2006,Ericson2008,Wong2018,Galardini2019,
DavisKaplan2004,Brown2006,Berry2011,LeeW2005,Guan2020}. Each dataset measures
the phenotype of yeast gene-deletion strains under a collection of chemical,
environmental, or genetic conditions. For a given dataset, let \(N\) denote
the number of assayed genes and \(K\) the number of experimental conditions,
both of which may vary across datasets. We index genes by
\(i\in\{1,\ldots,N\}\) and conditions by \(k\in\{1,\ldots,K\}\), and denote
the phenotype response of gene \(i\) under condition \(k\) by \(z_{ki}\).
Because some gene-condition measurements are unavailable, all training and
evaluation procedures are performed using only the observed responses.

For each gene, a pretrained biological sequence encoder transforms its
sequence into a fixed-dimensional representation. Depending on the
representation setting, we use ESM-650M \citep{lin2023esm2} to encode the
protein sequence, Shorkie \citep{chao2025shorkie} to encode the DNA sequence,
or Yorzoi \citep{schneider2025yorzoi} to encode the regulatory sequence. We denote the
resulting representation of gene \(i\) by
\(\mathbf x_i\in\mathbb R^d\), where \(d\) depends on the selected encoder.
For each dataset, we train a single multi-output predictor
\(f(\cdot;\boldsymbol\theta)\), parameterized by
\(\boldsymbol\theta\), to jointly predict the phenotype responses across all
\(K\) conditions. Given the representation of gene \(i\), the predictor
produces
\[
\widehat{\mathbf z}_i
=
f(\mathbf x_i;\boldsymbol\theta)
\in\mathbb R^K,
\]
where
\(\widehat z_{ki}=[f(\mathbf x_i;\boldsymbol\theta)]_k\)
denotes the predicted phenotype under condition \(k\). The prediction loss is
computed only over observed gene-condition responses.

For random-split evaluation, the genes with observed responses are divided
separately for each condition \(k\) into disjoint training, validation, and
test sets, indexed by
\(\mathcal I_k^{\mathrm{train}}\),
\(\mathcal I_k^{\mathrm{val}}\), and
\(\mathcal I_k^{\mathrm{test}}\), respectively. Because the split is performed
independently for each condition, the same gene may belong to different splits
under different conditions. The same condition-specific partitions are used
across representations, prediction backbones, training objectives, and
optimization seeds. The predictor \(f_k\) is fitted using
\(\mathcal I_k^{\mathrm{train}}\), selected using
\(\mathcal I_k^{\mathrm{val}}\), and evaluated using
\(\mathcal I_k^{\mathrm{test}}\). All response-space quantities used by RSER
are computed separately for each condition using only the responses indexed
by \(\mathcal I_k^{\mathrm{train}}\).

\subsection{Response-Space Allocation}
\label{sec:response_space_allocation}

Under ordinary squared-error training, the optimization budget assigned to a portion of the response
range grows with the number of observations it contains. RSER instead assigns a baseline budget
according to the numerical range represented by each observed response value. This allocation is
constructed separately for each condition.

For condition \(k\), let \(R_k\) denote the number of distinct responses observed among the training
genes in \(\mathcal I_k^{\mathrm{train}}\). We arrange these distinct response locations in ascending
order as
\(
u_{k1}
<
u_{k2}
<
\cdots
<
u_{kR_k},
\label{eq:distinct_response_locations}
\)
where \(u_{kr}\) is the \(r\)-th response location and
\(r\in\{1,\ldots,R_k\}\).
For each response location \(u_{kr}\), we define its multiplicity as
\begin{equation}
m_{kr}
=
\sum_{i\in\mathcal I_k^{\mathrm{train}}}
\mathds{1}\!\left[z_{ki}=u_{kr}\right],
\label{eq:response_multiplicity}
\end{equation}
where \(m_{kr}\) is the number of training genes sharing that response location.
Each distinct response value is associated with a one-dimensional cell
bounded by the midpoints between adjacent response locations. We define the
width of the cell represented by \(u_{kr}\) as
\begin{equation}
\ell_{kr}
=
\begin{cases}
\revised{u_{k2}-u_{k1}},
& r=1, \\[6pt]
\dfrac{u_{k,r+1}-u_{k,r-1}}{2},
& 1<r<R_k, \\[6pt]
\revised{u_{kR_k}-u_{k,R_k-1}},
& r=R_k.
\end{cases}
\label{eq:response_cell_width}
\end{equation}
For a training gene \(i\) with \(z_{ki}=u_{kr}\), we define its baseline
response-space allocation as
\begin{equation}
a_{ki}
=
\frac{\ell_{kr}}{m_{kr}}.
\label{eq:response_space_allocation}
\end{equation}
The cell width determines the total baseline budget assigned to \(u_{kr}\), and
division by \(m_{kr}\) distributes that budget among the training genes sharing
the same response location. Its total allocation therefore depends only on its
numerical coverage.


\subsection{Dynamic Response-Conditioned Error Estimation}
\label{sec:error_profile}

For each condition \(k\), training begins with ordinary MSE for
\(E_{\mathrm{warm}}\) epochs, producing the warm-up parameters
\(\boldsymbol\theta_k^{(0)}\). RSER then enters a dynamic reweighting stage in
which the response-conditioned error profile and sample weights are repeatedly
updated as the predictor evolves. Let \(s\in\{1,\ldots,S\}\) index these
reweighting updates. At reweighting update \(s\), the absolute residual of training gene
\(i\in\mathcal I_k^{\mathrm{train}}\) is
\begin{equation}
e_{ki}^{(s)}
=
\left|
f_k
\left(
\mathbf x_i;
\boldsymbol\theta_k^{(s-1)}
\right)
-
z_{ki}
\right|.
\label{eq:current_residual}
\end{equation}

For each distinct response location \(u_{kr}\), we then average the residuals
of the training genes sharing that response location:
\begin{equation}
\overline e_{kr}^{(s)}
=
\frac{1}{m_{kr}}
\sum_{\substack{
i\in\mathcal I_k^{\mathrm{train}}\\
z_{ki}=u_{kr}
}}
e_{ki}^{(s)}.
\label{eq:location_residual}
\end{equation}
This yields one residual estimate for each response location and prevents
repeated observations of the same response location from receiving additional
influence when fitting the error profile. 
The location-level residuals
\(\overline e_{kr}^{(s)}\) provide discrete estimates of the
current prediction discrepancy across the response space. The log-transformed 
residual at response location \(u_{kr}\) is
\begin{equation}
\widetilde e_{kr}^{(s)}
=
\log
\left(
\overline e_{kr}^{(s)}
+
\delta_k^{(s)}
\right),
\label{eq:log_location_residual}
\end{equation}
where the log offset is
\begin{equation}
\delta_k^{(s)}
=
\alpha
\operatorname{median}_{i\in\mathcal I_k^{\mathrm{train}}}
e_{ki}^{(s)}.
\label{eq:log_offset}
\end{equation}
Here \(\alpha>0\) controls the offset relative to the current residual
scale. \revised{If the median residual is zero, it is replaced by 1 in
Eqs.~\eqref{eq:log_offset} and~\eqref{eq:rser_eps_floor}, so that both
\(\delta_k^{(s)}\) and \(\epsilon_k^{(s)}\) remain positive.}

Let
\(\mathbf b(z)=[b_1(z),\ldots,b_J(z)]^\top\in\mathbb R^J\)
denote a \(J\)-dimensional spline basis evaluated at response location \(z\).
The vector
\(\boldsymbol\beta\in\mathbb R^J\) contains the corresponding spline
coefficients, so that
\(\mathbf b(z)^\top\boldsymbol\beta\) gives the fitted transformed residual at
\(u_{kr}\). Let \(\mathbf P\in\mathbb R^{J\times J}\) denote the roughness-penalty
matrix. At reweighting update \(s\), we fit the penalized objective
\begin{equation}
J_k^{(s)}(\boldsymbol\beta)
=
\sum_{r=1}^{R_k}
\ell_{kr}
\left[
\widetilde e_{kr}^{(s)}
-
\mathbf b(u_{kr})^\top\boldsymbol\beta
\right]^2
+
\lambda_k^{(s)}
\boldsymbol\beta^\top
\mathbf P
\boldsymbol\beta,
\label{eq:error_profile_objective}
\end{equation}
and take the spline coefficients to be its minimizer,
\begin{equation}
\widehat{\boldsymbol\beta}_k^{(s)}
=
\arg\min_{\boldsymbol\beta}
J_k^{(s)}(\boldsymbol\beta).
\label{eq:error_profile_fit}
\end{equation}
where \(\lambda_k^{(s)}\geq0\) controls the smoothness of the fitted profile.
Weighting each location by \(\ell_{kr}\) makes the fit reflect its numerical
coverage along the response space. The fitted profile is then transformed back 
to the original residual scale:
\begin{equation}
\widehat d_k^{(s)}(z)
=
\max
\left\{
\exp
\left(
\mathbf b(z)^{\top}
\widehat{\boldsymbol\beta}_k^{(s)}
\right)
-
\delta_k^{(s)},
\,0
\right\}.
\label{eq:error_profile}
\end{equation}
The function \(\widehat d_k^{(s)}(z)\) provides a smooth estimate of the
current absolute residual at response location \(z\).

\subsection{RSER Objective and Optimization}
\label{sec:rser_objective}

RSER combines the fixed response-space allocation with the dynamically updated
error profile. For training gene \(i\in\mathcal I_k^{\mathrm{train}}\), the
unnormalized weight at reweighting update \(s\) is
\begin{equation}
\widetilde w_{ki}^{(s)}
=
\underbrace{
a_{ki}
}_{\text{response-space allocation}}
\underbrace{
\left[
\widehat d_k^{(s)}(z_{ki})
+ \epsilon_k^{(s)}
\right]
}_{\text{error adaptation}},
\label{eq:rser_unnormalized}
\end{equation}
where the adaptive floor is
\begin{equation}
\epsilon_k^{(s)}
=
\eta
\operatorname{median}_{i\in\mathcal I_k^{\mathrm{train}}}
e_{ki}^{(s)}.
\label{eq:rser_eps_floor}
\end{equation}
with \(\eta>0\) controlling the baseline contribution of the error-adaptation
term. This floor preserves the response-space allocation when the estimated
regional residual is close to zero.

The weights are normalized separately for each readout:
\begin{equation}
w_{ki}^{(s)}
=
\frac{
\widetilde w_{ki}^{(s)}
}{
\displaystyle
\sum_{j\in\mathcal I_k^{\mathrm{train}}}
\widetilde w_{kj}^{(s)}
},
\qquad
\sum_{i\in\mathcal I_k^{\mathrm{train}}}
w_{ki}^{(s)}
=
1.
\label{eq:rser_weight}
\end{equation}

Using these weights, the RSER objective for readout \(k\) is
\begin{equation}
\mathcal L_k^{(s)}
=
\sum_{i\in\mathcal I_k^{\mathrm{train}}}
\operatorname{sg}
\left(
w_{ki}^{(s)}
\right)
\left[
f_k
\left(
\mathbf x_i;
\boldsymbol\theta_k
\right)
-
z_{ki}
\right]^2,
\label{eq:rser_loss}
\end{equation}
where \(\operatorname{sg}(\cdot)\) denotes the stop-gradient operation. The
weights are treated as constants during model optimization and are recomputed
as the predictor evolves.

After the MSE warm-up, each reweighting update recomputes the training
residuals, aggregates them at the observed response locations, refits the smooth
error profile, and updates the RSER weights. The resulting weights are retained
until the next reweighting update. The complete training procedure is provided
in \changed{Appendix C} (Training Algorithm subsection).

The response-cell construction, spline configuration, smoothing-parameter
selection, nonnegativity operation, warm-up duration, and reweighting interval
are determined using training or validation data only. Further implementation
details and hyperparameter settings are provided in \changed{Appendices C and A}.

\subsection{Allocation Identity}
\label{sec:rser_identity}

Let \(\widetilde W_{kr}^{(s)}\) denote the total unnormalized weight assigned
to the training genes at response location \(u_{kr}\).

\paragraph{Equal allocation for equal response space coverage.}
For two sets of response locations \(\mathcal R_1\) and \(\mathcal R_2\) over
which the fitted error profile takes the same constant value, their total
allocations satisfy
\begin{equation}
\frac{
\sum_{r\in\mathcal R_1}\widetilde W_{kr}^{(s)}
}{
\sum_{r\in\mathcal R_2}\widetilde W_{kr}^{(s)}
}
=
\frac{
\sum_{r\in\mathcal R_1}\ell_{kr}
}{
\sum_{r\in\mathcal R_2}\ell_{kr}
}.
\label{eq:range_proportionality}
\end{equation}
The total allocation is therefore proportional to the numerical response space
covered by each set. Sets with equal total coverage receive equal optimization
budgets regardless of their sample counts.

\paragraph{Invariance to exact sample replication.}
For \(q\) exact copies of all training observations sharing response value
\(u_{kr}\), let \(\widetilde W_{kr}^{(s)}(q)\) denote the resulting total
allocation at that response location. Holding the current error profile and
adaptive floor fixed, the total allocation does not depend on \(q\),
\begin{equation}
\widetilde W_{kr}^{(s)}(q)
=
\widetilde W_{kr}^{(s)}(1),
\qquad
\forall q\in\mathbb N_{+},
\label{eq:replication_invariance}
\end{equation}
Thus, the total allocation at a response location is independent of the number
of exact copies. Replication only distributes the same optimization budget
among more observations.

\paragraph{Recovery of the baseline allocation under uniform error.}
For a fitted error profile that is constant across the training response range,
such that \(\widehat d_k^{(s)}(z)=c\), the normalized RSER weights satisfy
\begin{equation}
w_{ki}^{(s)}
=
\frac{
a_{ki}
}{
\displaystyle
\sum_{j\in\mathcal I_k^{\mathrm{train}}}a_{kj}
}.
\label{eq:baseline_recovery}
\end{equation}
Thus, when prediction error does not vary across the response range, the common
error adaptation factor cancels during normalization. RSER then recovers the
original response space allocation without introducing unnecessary regional
redistribution.
Formal statements and proofs are provided in \changed{Appendix C} (Theoretical Properties subsection).
\subsection{Experimental Setup}
\label{sec:experimental_setup}

We evaluate quantitative gene-deletion phenotype prediction on ten independently 
published yeast growth phenotype datasets
\citep{Vieitez2021,Parsons2006,Ericson2008,Wong2018,Galardini2019,
DavisKaplan2004,Brown2006,Berry2011,LeeW2005,Guan2020}.
The datasets were obtained from their original publications and processed following the 
harmonization procedure introduced by the Yeast Phenome \citep{turco2023global}.
Within each dataset, the observed genes within each experimental condition are randomly divided
into training, validation, and test subsets using a 68\%/12\%/20\% split. All observed training 
entries across conditions are then used jointly to train a single model, which is evaluated 
on all held-out test entries. We repeat the partitioning procedure using five random seeds 
and use the same split across all sequence-derived representations, predictive backbones, 
and training objectives within each seed.

We use ESM-650M protein embeddings as the primary gene representation in the main experiments. 
We additionally evaluate Shorkie DNA embeddings and Yorzoi regulatory-sequence embeddings to 
examine whether the observed response-space imbalance and the effect of RSER transfer across 
sequence representations. 
We use an MLP as the primary backbone for controlled comparisons among training objectives. 
AttentionPool, GAT, and Hypergraph models are additionally evaluated to assess transfer 
across predictive architectures. We compare ordinary MSE with LDS \citep{yang2021dir}, 
Balanced MSE \citep{ren2022balanced}, SERA \citep{ribeiro2020}, and the proposed RSER 
objective. Within each backbone and random seed, all objectives use the same data split, 
model initialization, optimization schedule, and backbone hyperparameters. Objective-specific 
hyperparameters are selected using only the validation set, with the search spaces and 
selected values reported in \changed{Appendix A}. \revised{Each} metric is first averaged
over five random seeds within each dataset and then averaged equally across the ten datasets. 
\revised{Unless stated otherwise, we} report the standard deviation across the ten dataset-level means.

We report $R^2$, MAE, and Spearman correlation as aggregate measures of predictive 
performance. To evaluate performance across the response range, we define many-shot, 
medium-shot, and few-shot regions separately within each experimental condition using 
only its training responses \citep{yang2021dir}. Validation and test observations are 
assigned to these training-defined regions according to their true response values. 
We report MAE within each region and its percentage change relative to ordinary MSE 
training. We additionally report NID, which quantifies systematic contraction of 
predictions toward the center of the response range.

Following the shot-based evaluation framework of \citet{yang2021dir}, we partition the 
training response range within each experimental condition into $B{=}30$ equal-width bins. 
We classify bins containing at least 100 training observations as many-shot, bins containing 
20 to 99 observations as medium-shot, and bins containing 1 to 19 observations as few-shot. 
Each validation or test observation inherits the shot category of the training-defined bin 
containing its true response value. Held-out observations do not influence the bin boundaries 
or shot assignments.

NID measures the deviation of the \revised{smoothed response-conditioned prediction profile} from the identity function 
across the response range. It is normalized by response variance and weighted by 
response-space coverage rather than sample frequency, so densely populated regions do not 
dominate the metric. The complete NID definition, treatment of empty bins, and \revised{Few W/T/L} are provided in \changed{Appendix B} (Evaluation Protocol).

\begin{figure*}[t]
    \centering
    \includegraphics[width=\textwidth]{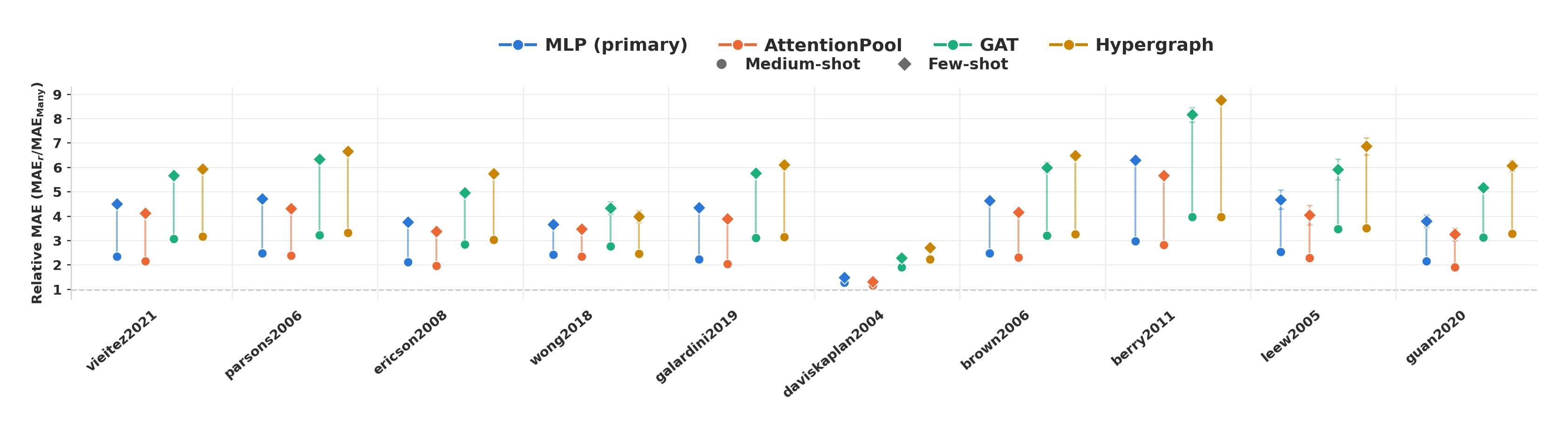}
    \caption{
    Regional errors under MSE across ten yeast gene-deletion phenotype datasets and four backbones. Medium- and few-shot MAE are normalized by many-shot MAE within each dataset, backbone, and seed; points and error bars show the five-seed mean and standard deviation. Absolute regional errors, aggregate metrics, and NID are reported in \changed{Appendix D}.
    }
    \label{fig:aggregate_masks_regional}
\end{figure*}

\subsection{Aggregate Accuracy Masks Uneven Response-Space Recovery}
\label{sec:aggregate_masks_regional}

Before comparing training objectives, we examine whether aggregate metrics mask uneven 
performance across the response range. Under ordinary MSE training, few-shot MAE is 
$1.3\times$ to $8.8\times$ larger than many-shot MAE across the evaluated datasets and 
backbones (Figure~\ref{fig:aggregate_masks_regional}). This pattern persists across MLP, 
AttentionPool, GAT, and Hypergraph models.

\begin{table*}[t]
\centering
\caption{Few-shot MAE change (\%) relative to MSE at matched increases in
overall MAE, MLP backbone. For each column, the strength of every objective is
set so that its overall MAE is the stated percentage above that of MSE.
Values are averaged over the ten datasets; $\pm$ is the standard deviation
over five seeds. Bold marks the largest reduction.}
\label{tab:matched_cost}
\footnotesize
\begin{tabular}{lcccccc}
\toprule
Few-shot MAE $\Delta\%$ $\downarrow$ & Overall +2.5\% & Overall +5\% & Overall +7.5\% & Overall +10\% & Overall +12.5\% & Overall +15\%\\
\midrule
Balanced MSE & +0.80 $\pm$ 0.66 & -1.58 $\pm$ 0.65 & -3.93 $\pm$ 0.82 & -6.14 $\pm$ 0.82 & -7.65 $\pm$ 0.59 & -9.09 $\pm$ 0.91\\
LDS          & -1.94 $\pm$ 0.72 & -2.54 $\pm$ 0.40 & -2.82 $\pm$ 0.71 & -2.88 $\pm$ 0.59 & -2.72 $\pm$ 0.69 & -2.89 $\pm$ 0.57\\
SERA         & -1.41 $\pm$ 0.44 & -2.26 $\pm$ 0.50 & -2.95 $\pm$ 0.62 & -3.17 $\pm$ 0.59 & -3.30 $\pm$ 0.64 & -3.45 $\pm$ 0.45\\
DenseLoss    & -1.34 $\pm$ 0.46 & -2.49 $\pm$ 0.54 & -3.58 $\pm$ 0.59 & -4.17 $\pm$ 0.44 & -4.62 $\pm$ 0.40 & -4.72 $\pm$ 0.44\\
\textbf{RSER} & \textbf{-4.08 $\pm$ 0.56} & \textbf{-6.21 $\pm$ 0.37} & \textbf{-7.81 $\pm$ 0.39} & \textbf{-8.49 $\pm$ 0.84} & \textbf{-9.43 $\pm$ 1.34} & \textbf{-9.52 $\pm$ 0.45}\\
\bottomrule
\end{tabular}
\end{table*}

\subsection{\revised{Trade-off Between Overall and Few-Shot MAE}}
\label{sec:standard_tradeoff}

\revised{Table~\ref{tab:matched_cost} shows the trade-off between overall MAE and few-shot MAE.
For each objective, we set its strength so that its overall MAE exceeds that of MSE by a fixed
percentage, and report the resulting few-shot MAE change. RSER gives the largest few-shot
reduction at every level, from $4.08\%$ at $+2.5\%$ to $9.52\%$ at $+15\%$. LDS, SERA, and
DenseLoss reduce few-shot MAE by at most $4.72\%$ at any level. Balanced MSE increases few-shot
MAE at $+2.5\%$, but its reduction grows with the overall MAE increase and approaches that of
RSER at $+15\%$.}

\subsection{Component Analysis of the Regional-Performance Trade-off}
\label{sec:component_ablation}

Table~\ref{tab:mlp_ablation} shows that response-space allocation provides the 
main few-shot improvement, while residual adaptation and smoothing improve the trade-off. 
RSER reduces few-shot MAE by $7.6\%$, outperforming the individual component variants 
while maintaining a lower overall cost than Static RSER and Response-space only.

\begin{table}[t]
\centering
\caption{
MLP component ablation across ten yeast gene-deletion phenotype datasets. Few and Overall 
report MAE changes relative to MSE, while NID and $R^2$ are absolute values. 
Bold denotes the best value in each column.
}

\label{tab:mlp_ablation}
\small
\resizebox{\columnwidth}{!}{
\begin{tabular}{lcccc}
\toprule
Variant
& Few $\Delta\%$ $\downarrow$
& Overall $\Delta\%$ $\downarrow$
& NID $\downarrow$
& $R^2$ $\uparrow$\\
\midrule
MSE
& 0.0
& 0.0
& 0.391 $\pm$ 0.157
& \textbf{0.367 $\pm$ 0.170}\\
Error-only
& -2.4 $\pm$ 2.8
& \textbf{+5.4 $\pm$ 3.3}
& 0.379 $\pm$ 0.154
& 0.323 $\pm$ 0.187\\
Response-space only
& -4.4 $\pm$ 4.3
& +22.9 $\pm$ 4.9
& 0.371 $\pm$ 0.164
& 0.145 $\pm$ 0.240\\
\textbf{Static RSER}
& \textbf{-8.0 $\pm$ 6.0}
& +29.4 $\pm$ 13.6
& 0.364 $\pm$ 0.175
& 0.078 $\pm$ 0.219\\
Unsmoothed RSER
& -5.3 $\pm$ 3.8
& +18.6 $\pm$ 3.9
& 0.364 $\pm$ 0.164
& 0.199 $\pm$ 0.196\\
\textbf{RSER}
& -7.6 $\pm$ 2.1
& +14.0 $\pm$ 2.9
& \textbf{0.343 $\pm$ 0.149}
& 0.240 $\pm$ 0.185\\
\bottomrule
\end{tabular}
}
\end{table}

\subsection{The Effect of RSER Transfers Across Architectures}
\label{sec:framework_transfer}

Across four backbones, RSER improves few-shot MAE in \revised{36} of 40 dataset-backbone 
combinations and reduces NID for every backbone (Table~\ref{tab:crossarch_standard}). 
The magnitude of the gain and the aggregate-performance cost varies across architectures.

\begin{table}[t]
\centering
\caption{
RSER versus MSE across four predictive backbones on the ten yeast gene-deletion phenotype 
datasets.
}

\label{tab:crossarch_standard}
\small
\resizebox{\columnwidth}{!}{
\begin{tabular}{lcccc}
\toprule
Backbone
& Few $\Delta\%$ $\downarrow$
& NID Reduction $\uparrow$
& Overall $\Delta\%$ $\downarrow$
& Few W/T/L\\
\midrule
MLP
& -7.6 $\pm$ 2.1
& 14.0\% $\pm$ 6.9
& +14.0 $\pm$ 2.9
& 10/0/0\\
AttentionPool
& -6.4 $\pm$ 4.3
& 10.4\% $\pm$ 10.5
& +19.8 $\pm$ 3.8
& \revised{9/0/1}\\
GAT
& -12.9 $\pm$ 13.1
& 10.8\% $\pm$ 18.2
& +37.2 $\pm$ 13.9
& \revised{7/0/3}\\
Hypergraph
& -12.6 $\pm$ 7.4
& 3.8\% $\pm$ 13.4
& +38.2 $\pm$ 15.8
& 10/0/0\\
\midrule
\textbf{Average}
& \textbf{-9.9 $\pm$ 8.2}
& \textbf{9.7\% $\pm$ 13.0}
& \textbf{+27.3 $\pm$ 14.9}
& \textbf{\revised{36/0/4}}\\
\bottomrule
\end{tabular}
}
\end{table}

\subsection{RSER Transfers Across Input Representations}
\label{sec:embedding_transfer}

Across three input representations, RSER improves few-shot MAE in \revised{29} of 30 dataset-representation comparisons (Table~\ref{tab:embedding_transfer}). Shorkie achieves the largest few-shot improvement ($11.2\%$), while ESM-650M provides the best trade-off between few-shot gain, NID reduction, and overall cost. Yorzoi yields a smaller $5.0\%$ improvement.

\begin{table}[t]
\centering
\caption{
RSER versus MSE across three input representations using the MLP backbone.
}
\label{tab:embedding_transfer}
\small
\resizebox{\columnwidth}{!}{
\begin{tabular}{lcccc}
\toprule
Embedding
& Few $\Delta\%$ $\downarrow$
& NID Reduction $\uparrow$
& Overall $\Delta\%$ $\downarrow$
& Few W/T/L\\
\midrule
ESM-650M
& -7.6 $\pm$ 2.1
& \textbf{14.0\% $\pm$ 6.9}
& \textbf{+14.0 $\pm$ 2.9}
& \textbf{10/0/0}\\
Shorkie
& \textbf{-11.2 $\pm$ 8.0}
& 10.7\% $\pm$ 10.6
& +36.6 $\pm$ 8.0
& \revised{9/0/1}\\
Yorzoi
& -5.0 $\pm$ 4.1
& 1.8\% $\pm$ 10.1
& +15.7 $\pm$ 10.9
& \textbf{\revised{10/0/0}}\\
\bottomrule
\end{tabular}
}
\end{table}

\begin{figure*}[t]
    \centering
    \includegraphics[width=\textwidth]{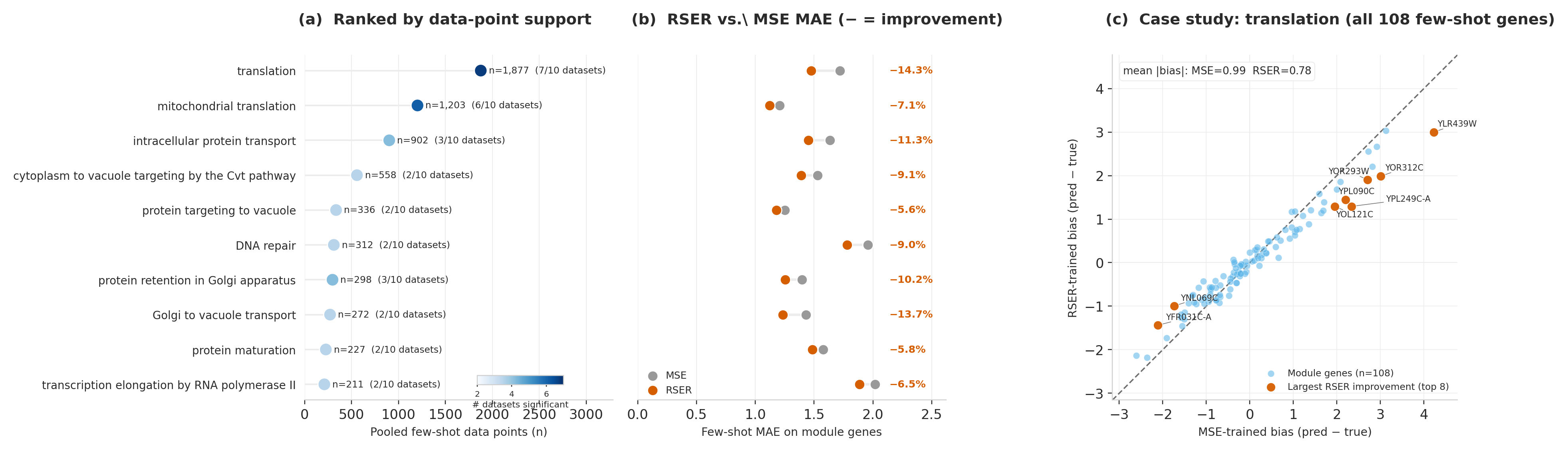}
    \caption{
Biological modules enriched in few-shot response regions. \textbf{a}, Functional modules \revised{ranked by the number of few-shot observations}. \textbf{b}, Few-shot MAE under MSE and RSER for the same modules. \textbf{c}, Prediction bias under MSE and RSER for genes in the translation module; labeled genes show the largest bias reductions.
}

    \label{fig:module_summary}
\end{figure*}

\subsection{RSER Improves Prediction for Biologically Meaningful Sparse Responses}
\label{sec:ribo_module}

Few-shot regions are defined by training-sample density. To characterize the biological functions associated with these regions, GO Biological Process enrichment was performed independently on each of the ten datasets using all evaluable genes as the background and the corresponding few-shot genes as the foreground (one-sided binomial test followed by Fisher's exact test; Benjamini--Hochberg FDR $<0.05$). GO terms with substantially overlapping annotated genes were merged into functional modules. For visualization and comparison, the ten modules containing the largest numbers of few-shot observations were selected for subsequent analysis.

Among the selected modules, the translation module \(\)(GO:0006412 \textit{translation} and GO:0002181 \textit{cytoplasmic translation}) is significantly enriched in 7 of the 10 datasets (odds ratio $2.8\times$--$7.6\times$, FDR $5.3\times10^{-12}$--$0.014$), while mitochondrial translation (GO:0032543) is enriched in 6 datasets. The remaining selected modules include tRNA aminoacylation, Golgi protein retention, and DNA repair/recombination-related processes (Figure~\ref{fig:module_summary}a). These results suggest that genes in sparse response regions are associated with recurrent biological functions across multiple datasets.

The translation module was used as a representative example for further analysis. Pooling its 108 genes across the 7 datasets where it is significantly enriched (1,877 few-shot test observations), RSER reduces few-shot MAE from $1.721$ to $1.475$, corresponding to a $14.3\%$ improvement (Figure~\ref{fig:module_summary}b). Positive improvements are observed across all ten selected modules, with gains ranging from $3.4\%$ to $14.3\%$. For the 108 translation-module genes, the mean absolute bias decreases from $0.99$ under MSE to $0.78$ under RSER when each gene is weighted equally, corresponding to a $21\%$ reduction (Figure~\ref{fig:module_summary}c). Together, these results suggest that RSER provides more accurate predictions than conventional MSE optimization for genes belonging to biological modules enriched in sparse response regions.
\section{Discussion}
\label{sec:discussion}

\paragraph{Aggregate accuracy does not imply uniform response-space recovery.}
Models trained with ordinary MSE show substantial variation in error across the response range 
despite nontrivial aggregate predictive performance (Figures~\ref{fig:overview} and~\ref{fig:aggregate_masks_regional}). 
Across the evaluated datasets and backbones, few-shot MAE is $1.3\times$ to $8.8\times$ larger 
than many-shot MAE. Thus, sample-averaged metrics alone do not fully characterize predictive 
performance in sparsely represented response regions.

\paragraph{Training objectives produce different regional trade-offs.}
The evaluated objectives differ in how they distribute error across the response range 
(Table~\ref{tab:matched_cost}). \revised{At every level of overall MAE increase, RSER gives the
largest few-shot reduction, and LDS, SERA, and DenseLoss give smaller reductions. Balanced MSE
gains more few-shot reduction as the overall MAE increase grows and approaches RSER at the
highest level.} 
These results suggest that improved sparse-range recovery is not generally obtained without 
changes in performance elsewhere.

\paragraph{Sparse response regions can contain recurring biological structure.}
Although shot regions are defined only by response density, the few-shot genes are enriched 
for recurring biological modules across datasets. Translation is the most recurrent module, 
appearing in 7 of 10 datasets, and RSER reduces its pooled few-shot MAE by $14.3\%$. 
All ten recurrent modules show nonnegative improvement under RSER. These results suggest 
that sparse response regions are not necessarily biologically arbitrary, although the 
enrichment analysis does not establish a causal relationship between module membership and 
prediction difficulty.

\section{Conclusion}

Across ten yeast growth phenotype datasets, aggregate metrics mask substantially larger errors in sparsely represented response regions across architectures and sequence representations. RSER dynamically balances response-space coverage and regional prediction error, providing the strongest and most consistent medium- and few-shot recovery among the evaluated objectives, albeit at some aggregate-performance cost, while also improving biologically meaningful sparse responses. These findings motivate reporting regional errors alongside aggregate metrics, although generalizability beyond the evaluated yeast phenotypes and architectures remains to be established.

\newpage
\section*{Acknowledgments}
\revised{This work was partially supported by US National Science Foundation IIS-2412195, CCF-2400785, the Cancer Prevention and Research Institute of Texas (CPRIT) award (RP230363), the National Institutes of Health (NIH) R01 awards (1R01AI190103-01 and 1R01LM015497-01).}

\bibliography{references}
\newpage
\appendix

\section{Appendix A: Experimental and Implementation Details}
\label{app:implementation}

\subsection{Dataset Sources and Preprocessing}
\label{app:datasets}

The ten yeast gene-deletion phenotype datasets used throughout the main text
\citep{Vieitez2021,Parsons2006,Ericson2008,Wong2018,Galardini2019,
DavisKaplan2004,Brown2006,Berry2011,LeeW2005,Guan2020} are ten independently
published chemical-genomic and colony-growth screens, each measuring the
growth phenotype of a gene-deletion collection under a set of experimental conditions
specific to its own publication. Each dataset's $K$ columns correspond to the
distinct experimental conditions (compound, dose, temperature, or timepoint)
reported in its source publication. All ten were processed through the same
harmonization pipeline, introduced by the Yeast Phenome resource
\citep{turco2023global}, which reindexes every dataset onto a common gene
axis and applies the same mode-relative growth-phenotype-scoring convention; 
the gene (row) axis is shared and fixed across all ten datasets at
$N=4554$ \emph{S.\ cerevisiae} genes (systematic ORF names). Missing gene--condition pairs are retained as
missing rather than imputed. Table~\ref{tab:app_dataset_stats} reports
per-dataset provenance and coverage statistics.
Each response value \(z_{ki}\) is the processed growth-phenotype
score produced by the Yeast Phenome pipeline from the original
colony-size or pooled-culture measurements. These processed scores
are used for model training, model selection, and evaluation.

The ten datasets span a range of experimental designs and missingness levels:
pooled-culture (barseq or microarray) competition assays (Berry, Ericson,
Guan, Parsons, Wong) and individual colony-size assays (Galardini, Vieitez)
in homozygous or haploid deletion collections, with condition axes ranging
from single-mechanism dose series (e.g.\ Davis-Kaplan: iron/copper chelation;
Guan: azole antifungals targeting a single enzyme) to broad chemical-genomic
compound panels (Parsons) and a temperature-gradient design (Vieitez).
Missingness ranges from 3.40\% (Vieitez) to 37.35\% (Guan), the latter
reflecting incomplete gene coverage.

\begin{table*}[t]
\centering
\caption{Provenance and coverage statistics for the ten yeast gene-deletion
phenotype datasets used throughout the main paper's experiments. $K$ is the
number of experimental conditions (readout columns); missingness is the
fraction of gene--condition pairs without an observed response. All ten
datasets share the same $N=4554$ genes (rows).}
\label{tab:app_dataset_stats}
\footnotesize
\setlength{\tabcolsep}{4pt}
\begin{tabular}{lrrrrl}
\toprule
Dataset & PMID & $K$ & Observed pairs & Missing \% & Response range \\
\midrule
\citet{Vieitez2021} & 34663920 & 102 & 448{,}695 / 464{,}508 & 3.40 & [-16.42, 7.02] \\
\citet{Parsons2006} & 16901791 & 82 & 327{,}864 / 373{,}428 & 12.20 & [-18.14, 10.46] \\
\citet{Ericson2008} & 18688276 & 81 & 312{,}556 / 368{,}874 & 15.27 & [-11.13, 5.16] \\
\citet{Wong2018} & 29889214 & 48 & 191{,}982 / 218{,}592 & 12.17 & [-5.27, 3.50] \\
\citet{Galardini2019} & 31885205 & 38 & 165{,}245 / 173{,}052 & 4.51 & [-14.31, 6.99] \\
\citet{DavisKaplan2004} & 14594803 & 30 & 126{,}572 / 136{,}620 & 7.35 & [-4.78, 3.58] \\
\citet{Brown2006} & 16738548 & 27 & 101{,}297 / 122{,}958 & 17.62 & [-15.45, 10.58] \\
\citet{Berry2011} & 22102822 & 18 & 71{,}554 / 81{,}972 & 12.71 & [-19.08, 18.19] \\
\citet{LeeW2005} & 16121259 & 16 & 69{,}104 / 72{,}864 & 5.16 & [-17.10, 7.11] \\
\citet{Guan2020} & 32919014 & 16 & 45{,}648 / 72{,}864 & 37.35 & [-4.79, 30.59] \\
\midrule
Total & -- & 458 & 1{,}860{,}517 / 2{,}085{,}732 & 10.80 & [-19.08, 30.59] \\
\bottomrule
\end{tabular}
\end{table*}

\subsection{Data Splitting and Joint Prediction}
\label{app:random_split}

For each dataset, condition \(k\in\{1,\ldots,K\}\), and repeat seed
\(s\in\{0,\ldots,4\}\), we construct a condition-specific partition of
the full set of \(N=4554\) genes. A pseudo-random generator is initialized
from a deterministic hash of \((s,\text{dataset},k)\), and the gene indices
are uniformly shuffled. The first 20\% are assigned to
\(\mathcal I_k^{\mathrm{test}}\). Of the remaining 80\%, 15\% are assigned
to \(\mathcal I_k^{\mathrm{val}}\), and the rest to
\(\mathcal I_k^{\mathrm{train}}\). Before restricting the partitions to
genes with observed responses under condition \(k\), this yields
\begin{gather*}
n_{\mathrm{train}}=3098~(68.0\%),\\
n_{\mathrm{val}}=546~(12.0\%),\\
n_{\mathrm{test}}=910~(20.0\%).
\end{gather*}

Training, model selection, and evaluation use only observed responses
\(z_{ki}\) from the corresponding partition. Within each repeat, all 
methods use the same condition-specific splits.

\paragraph{Joint multi-output training.}
For a given dataset, backbone, seed, and training objective, a single model
\(f(\cdot;\boldsymbol\theta)\) (the main paper's Method section) is fit once, with a
\(K\)-dimensional output head producing a prediction for every condition of
that dataset simultaneously. Every observed training gene-condition pair \((k,i)\) with
\(i\in\mathcal I_k^{\mathrm{train}}\) contributes its own condition-specific
loss term to the shared parameters \(\boldsymbol\theta\), both directly and,
for backbones with condition-shared hidden layers (Appendix A),
through those shared layers. Model selection (early stopping,
Appendix A) and every response-space quantity used by
RSER (Appendix C) are likewise computed
condition-by-condition from \(\mathcal I_k^{\mathrm{val}}\) and
\(\mathcal I_k^{\mathrm{train}}\) respectively.

\subsection{Sequence Representations}
\label{app:representation}

Each gene is represented using one of three frozen, pretrained sequence
encoders, computed once and held fixed during downstream training. Table
\ref{tab:app_representations} summarizes all three. ESM-650M is the primary
representation used for all main results; Shorkie and Yorzoi are used only
in the representation-robustness comparison (Appendix D).
\begin{table*}[t]
    \centering
    \caption{
    Configuration of the three frozen input representations compared in the
    main paper's Table 4 (RSER transfer across input representations) and
    in Appendix D's representation-robustness tables. All representations
    cover the same 4,554 genes.
    }
    \label{tab:app_representations}
    \small
    \setlength{\tabcolsep}{3pt}
    \begin{tabular}{
    p{0.12\textwidth}
    p{0.22\textwidth}
    p{0.30\textwidth}
    p{0.25\textwidth}
    c
    }
    \toprule
    Representation
    & Checkpoint
    & Input
    & Feature extraction
    & \(d\) \\
    \midrule
    
    ESM-650M
    & ESM2-650M \citep{lin2023esm2}
    & Protein sequence, truncated to 1,022 residues
    & Mean pooling of the final hidden-layer representations over
    non-padding tokens
    & 1280 \\
    
    Shorkie
    & Shorkie\_LM \citep{chao2025shorkie}
    & A 16,384-bp sequence window centered at the gene midpoint
    & Mean pooling of the final transformer-block representations over
    bins covering the gene body
    & 384 \\
    
    Yorzoi
    & Yorzoi \citep{schneider2025yorzoi}
    & A 4,992-bp sequence window aligned to the ATG start codon
    & Mean pooling of the predicted coverage tracks over the central
    3,000-bp region
    & 162 \\
    
    \bottomrule
    \end{tabular}
    
    \vspace{2pt}
    \raggedright\footnotesize
    ESM-650M uses
    \texttt{facebook/esm2\_t33\_650M\_UR50D}.
    Shorkie uses the masked-DNA-language-model checkpoint
    \texttt{shorkie\_lm/train/model\_best.h5}, rather than the supervised
    fine-tuned model.
    Yorzoi uses \texttt{tom-ellis-lab/yorzoi}.
    For Yorzoi, reverse-strand genes are reverse-complemented so that all
    sequences share the same orientation relative to the ATG.
\end{table*}

\subsection{Predictive Backbones}
\label{app:backbones}

For each dataset, a single model jointly predicts the responses under all
\(K\) experimental conditions. Given the representation
\(\mathbf{x}_i\in\mathbb{R}^{d}\) of gene \(i\), each backbone outputs
\(\widehat{\mathbf{y}}_i\in\mathbb{R}^{K}\). A separate model is trained for
each dataset, backbone, random seed, and training objective. We denote by
\(\mathrm{MLP}(d_{\mathrm{in}},h,d_{\mathrm{out}})\) a decoder with two
hidden layers:
\[
\begin{array}{l}
\mathrm{Linear}(d_{\mathrm{in}},h) \\
\rightarrow\ \mathrm{ReLU} \\
\rightarrow\ \mathrm{Linear}(h,h) \\
\rightarrow\ \mathrm{ReLU} \\
\rightarrow\ \mathrm{Linear}(h,d_{\mathrm{out}}),
\end{array}
\]
where the output layer is linear. This decoder is applied directly to the
input gene representation for the MLP baseline and serves as the prediction
head following the relational encoders for AttentionPool, GAT, and
Hypergraph.

\paragraph{MLP.}
The MLP baseline predicts each gene independently, without exchanging
information between genes:
\begin{equation}
\widehat{\mathbf{y}}_i
=
\mathrm{MLP}(d,256,K)(\mathbf{x}_i).
\end{equation}

\paragraph{AttentionPool.}
AttentionPool allows each query gene to aggregate information from the
complete gene set. For each gene \(i\), separate linear projections produce
query, key, value, and own-gene representations:
{\small
\begin{equation}
\mathbf{q}_i=W_Q\mathbf{x}_i,\;
\mathbf{k}_i=W_K\mathbf{x}_i,\;
\mathbf{v}_i=W_V\mathbf{x}_i,\;
\mathbf{o}_i=W_O\mathbf{x}_i,
\end{equation}
}
where \(W_Q,W_K,W_V,W_O\in\mathbb{R}^{128\times d}\). Four-head scaled
dot-product attention, with a head dimension of 32, is used to aggregate
keys and values from all \(N=4554\) genes:
\begin{equation}
\mathbf{c}_i
=
\operatorname{MultiHeadAttn}
\left(
\mathbf{q}_i,
\{\mathbf{k}_j\}_{j=1}^{N},
\{\mathbf{v}_j\}_{j=1}^{N}
\right).
\end{equation}
The attention output \(\mathbf{c}_i\in\mathbb{R}^{128}\) summarizes the
information retrieved for gene \(i\) from all genes in the dataset. Because
this aggregation may dilute information specific to the query gene, we retain
a separate direct representation
\begin{equation}
\mathbf{o}_i = W_O\mathbf{x}_i \in \mathbb{R}^{128},
\end{equation}
which depends only on the embedding of gene \(i\) and does not pass through
the attention operation.

We then combine the global context and the query-specific representation by
concatenation:
\begin{equation}
\mathbf{z}_i
=
\operatorname{Concat}(\mathbf{c}_i,\mathbf{o}_i)
\in\mathbb{R}^{256}.
\end{equation}
The resulting representation is passed to the condition-specific prediction
head:
\begin{equation}
\widehat{\mathbf{y}}_i
=
\mathrm{MLP}(256,512,K)(\mathbf{z}_i).
\end{equation}

Thus, the prediction head receives both the context retrieved from the full
gene set through attention and a direct pathway preserving the original
information of the query gene.

\paragraph{Graph Attention Network.}
Following \citet{velickovic2017graph}, for each active gene representation, we construct a \(k\)-nearest-neighbor
graph using cosine similarity, with \(k=15\). The directed neighbor relation
is symmetrized according to
\begin{equation}
A\leftarrow\mathds{1}[A+A^\top>0],
\end{equation}
and self-loops are added. Gene representations are processed by three
graph-attention layers. Each layer uses four attention heads with a head
dimension of 32, resulting in a 128-dimensional representation per gene.
Attention coefficients are computed only over neighbors in the
\(k\)-NN graph, using a LeakyReLU activation with slope \(0.2\), followed by
a neighborhood-masked softmax. Attention parameters are initialized with
Xavier uniform initialization, and dropout with probability \(0.2\) is
applied between layers. The final node representation is passed to
\begin{equation}
\widehat{\mathbf{y}}_i
=
\mathrm{MLP}(128,512,K)(\mathbf{z}_i^{(3)}),
\end{equation}
where \(\mathbf{z}_i^{(3)}\) denotes the output of the third graph-attention
layer.

\paragraph{Hypergraph Network.}
The hypergraph backbone uses the same cosine-based \(k=15\) neighborhoods as
the GAT backbone. For each gene \(i\), one hyperedge is formed from the gene
itself and its 15 nearest neighbors, yielding one hyperedge per gene and
\(N\) overlapping hyperedges in total.

Following the node--hyperedge--node propagation structure of HGNN
\citep{feng2019hypergraph}, each layer first aggregates the representations
of nodes incident to each hyperedge and then propagates the resulting
hyperedge representation back to its incident nodes. Both stages use
degree-normalized mean aggregation followed by a learnable linear
transformation. Three such layers are used, with 128-dimensional hidden
representations and dropout \(0.2\) between layers. The final representation
is mapped to the condition-specific predictions through
\begin{equation}
\widehat{\mathbf{y}}_i
=
\mathrm{MLP}(128,512,K)(\mathbf{z}_i^{(3)}).
\end{equation}

\subsubsection{Transductive Feature Aggregation}
\label{app:transductive_backbones}

AttentionPool, GAT, and Hypergraph operate transductively over the complete
set of 4554 genes. Gene features associated with training, validation, and
test entries are therefore available when constructing the attention
context, \(k\)-NN graph, and hypergraph, as well as during relational
message passing. Response labels assigned to validation or test entries are
never used for structure construction, model fitting, early stopping, or
representation propagation.

We adopt this feature-transductive protocol because the per-condition random
split assigns gene--condition entries independently across the \(K\)
conditions. Consequently, the set of genes with observed training labels
can differ across conditions, and there is no single train-only gene subset
shared by all output dimensions.

\subsection{Training Objectives}
\label{app:losses}

For condition \(k\), let \(\mathcal{T}_k\) denote the set of observed
training entries. MSE, LDS, SERA, and RSER can all be expressed as
condition-wise weighted squared-error objectives,
\begin{equation}
\mathcal{L}_k
=
\sum_{i\in\mathcal{T}_k}
w_{ki}
\left(\widehat z_{ki}-z_{ki}\right)^2,
\;
w_{ki}
=
\frac{\widetilde w_{ki}}
{\sum_{j\in\mathcal{T}_k}\widetilde w_{kj}}.
\label{eq:weighted_mse_objectives}
\end{equation}
MSE, LDS, and SERA use static weights that remain fixed throughout
training, whereas RSER updates its weights according to the evolving
prediction errors.
\revised{The shared parameters are trained on the average of the
condition-wise objectives, \(\frac{1}{K}\sum_{k=1}^{K}\mathcal L_k\).
Because the weights of each condition sum to one, every condition
contributes equally to the joint loss, and MSE, LDS, SERA, and RSER use
the same condition-level normalization.}

\paragraph{MSE.}
Ordinary MSE assigns equal weight to every observed training entry:
\begin{equation}
w_{ki}=\frac{1}{|\mathcal{T}_k|}.
\end{equation}

\paragraph{LDS.}
Following \citet{yang2021dir}, label distribution smoothing is performed
separately for each condition using only its natural-scale training
responses. A smoothed empirical response density
\(\widehat p_k(z)\) is estimated from a Gaussian-smoothed histogram, and
entries are assigned square-root inverse-density weights:
\begin{equation}
w_{ki}
\propto
\widehat p_k(z_{ki})^{-1/2}.
\end{equation}

\paragraph{SERA.}
Following \citet{ribeiro2020}, we construct a condition-specific relevance
function \(\phi_k(z)\in[0,1]\) from the training-response distribution.
The relevance function assigns higher importance to responses in the two
tails and lower importance near the center. Training entries are weighted
according to
\begin{equation}
w_{ki}
\propto
\phi_k(z_{ki}).
\end{equation}

\paragraph{Balanced MSE.}
Balanced MSE \citep{ren2022balanced} is applied separately to each condition.
For a batch of \(n\) training entries, each prediction is compared with all
\(n\) target values in the batch. The target paired with that prediction is
treated as the correct match, while the remaining target values serve as
alternative matches.
\begin{equation}
\mathcal{L}_k^{\mathrm{BMC}}
=
-\frac{1}{n}
\sum_{a=1}^{n}
\log
\frac{
\exp\!\left[
-\frac{(\widehat z_{k,a}-z_{k,a})^2}{2\sigma_k^2}
\right]
}{
\sum_{b=1}^{n}
\exp\!\left[
-\frac{(\widehat z_{k,a}-z_{k,b})^2}{2\sigma_k^2}
\right]
}.
\label{eq:bmc}
\end{equation}
Thus, the target paired with each prediction is treated as the correct
match among the target values in the sampled batch. The condition-specific
scale \(\sigma_k^2>0\) is optimized jointly with the predictive backbone.

\begin{table*}[t]
    \centering
    \caption{Hyperparameter search ranges for every training objective. A single value marks a hyperparameter that is held fixed.}
    \label{tab:app_hyperparams}
    \footnotesize
    \begin{tabular}{lll}
    \toprule
    Objective & Hyperparameter & Search range \\
    \midrule
    MSE & \multicolumn{2}{l}{(uniform weight)} \\
    \midrule
    \multirow{4}{*}{LDS}
    & Strength $\gamma$ & $[0.1, 1]$ \\
    & Response-range bin count & $[30, 100]$ \\
    & Gaussian smoothing kernel $\sigma$ & $[1, 4]$ bins \\
    & Density floor & $10^{-6}$ \\
    \midrule
    \multirow{6}{*}{SERA}
    & Strength $\alpha$ & $[0.25, 1]$ \\
    & Center quantile (\texttt{SERA\_CENTER\_Q}) & $\{0.3, 0.5, 0.7\}$ \\
    & Relevance function & $\{$quantile, boxplot$\}$ \\
    & Boxplot coefficient & $[0.5, 3]$ \\
    & Tail & $\{$both, low, high$\}$ \\
    & Skewness adjustment & $\{$yes, no$\}$ \\
    \midrule
    \multirow{4}{*}{Balanced MSE}
    & $\sigma^2$ init.\ multiplier (\texttt{BMSE\_SIGMA2\_INIT\_MULT}) & $[0.01, 1]$ \\
    & $\sigma^2$ learnable (\texttt{BMSE\_SIGMA2\_LEARNABLE}) & $\{$yes, no$\}$ \\
    & Rows per group (\texttt{BMSE\_MAX\_NEG}) & $[256, 1024]$ \\
    & MSE-mixing weight (\texttt{BMSE\_MSE\_WEIGHT}) & 0.0 \\
    \midrule
    \multirow{3}{*}{DenseLoss}
    & Strength $\alpha$ & $[0.25, 4]$ \\
    & KDE bandwidth & $[0.25, 4]\times$ Silverman \\
    & Weight floor $\epsilon$ & $[10^{-6}, 0.2]$ \\
    \midrule
    \multirow{9}{*}{RSER}
    & Strength $\alpha$ & $[0.1, 1]$ \\
    & Warm-up length \(E_{\mathrm{warm}}\) & $[60, 240]$ epochs \\
    & Width-clipping quantile \(q_{\mathrm{clip}}\) (\texttt{CLIP\_Q}) & $[0.85, 0.95]$ \\
    & Error-term clipping quantile (\texttt{ERR\_CLIP\_Q}) & $[0.8, 1]$ \\
    & Reweighting update interval & 1 epoch \\
    & Residual floor coefficient (\texttt{EPS\_FRAC}) & 0.05 \\
    & Log-offset coefficient (\texttt{DELTA\_FRAC}) & 0.05 \\
    & Spline degree / max.\ interior knots & 3 (cubic) / 30 \\
    & Spline smoothness \(\lambda_e\) & 13 log-spaced values in $[10^{-3}, 10^{3}]$ \\
    \bottomrule
    \end{tabular}
\end{table*}

\paragraph{RSER.}
RSER retains the weighted-MSE form in
Equation~\ref{eq:weighted_mse_objectives}, but combines response-space
allocation with an error profile estimated from the current training
residuals. Unlike LDS and SERA, its weights are recomputed during training
to adapt emphasis toward response regions that remain difficult to predict.
The complete construction is provided in Appendix C.

\subsection{Training and Model Selection}
\label{app:optimization}

Unless otherwise specified, all backbones and training objectives use the
same optimization protocol. Models are trained with Adam using a learning
rate of \(10^{-3}\), weight decay \(10^{-5}\), and global gradient-norm
clipping at \(1.0\), without learning-rate scheduling. Training is
full-batch: each forward pass produces \(K\)-dimensional predictions for all
genes, while the loss for condition \(k\) is evaluated only over its observed
training entries \(\mathcal I_k^{\mathrm{train}}\). For Balanced MSE, 1024
training entries are sampled per condition and epoch because its pairwise
loss has quadratic complexity in the batch size.

Models are trained for at most 250 total epochs, including the
60-epoch warm-up. Validation is performed every
five epochs, and training stops after eight consecutive evaluations without
improvement. The selected checkpoint minimizes
\begin{equation}
\frac{1}{3}
\left(
\mathrm{MAE}_{\mathrm{many}}
+
\mathrm{MAE}_{\mathrm{medium}}
+
\mathrm{MAE}_{\mathrm{few}}
\right)
\end{equation}
on the validation split, giving equal importance to the three response regions.
\revised{Table~\ref{tab:app_hyperparams} lists the hyperparameter search ranges for every
training objective. Unless otherwise specified, all experiments use the configuration
selected on the validation split as described below.}

\paragraph{Hyperparameter selection.} For each training objective, we
selected a single shared hyperparameter configuration using only the
validation splits of the primary MLP backbone with ESM-650M
representations. For each candidate configuration, we first computed the
equally weighted mean of validation many-, medium-, and few-shot MAE
within each dataset, and then macro-averaged this criterion across the
ten datasets. The configuration minimizing this dataset-macro-averaged
validation criterion was selected. Once selected, the configuration was
frozen and reused across all datasets, random seeds, predictive
backbones, input representations, and test evaluations.

\paragraph{Random seeds.}
The repeat index determines both the condition-specific data partitions
and the model initialization using separate deterministic seed derivations.
The five reported repeats therefore capture variability from both data
partitioning and model initialization.

\subsection{Computational Resources and Reproducibility}
\label{app:compute}

\begin{itemize}
    \item \textbf{Hardware.} Single-GPU training throughout. 
    Runs were dispatched on the group cluster's NVIDIA H100 nodes.
    \item \textbf{Software.} Python 3.10, PyTorch 2.6 (CUDA 12.4), NumPy
    2.2, SciPy 1.15.
    \item \textbf{Training time.} Individual runs are short: full-batch
    training over at most 4554 genes for at most 250 epochs completes in a
    few seconds to low tens of seconds per run on a single H100 GPU.
    \item \textbf{Random-seed handling.} A single integer seed value
    (\(0,\ldots,4\)) determines the per-condition gene partition
    (independent of objective and backbone) and, jointly with the dataset,
    the model initialization.
    \item \textbf{Code and configuration release.} Code will be released under the MIT license upon acceptance.
\end{itemize}

\section{Appendix B: Evaluation Protocol}
\label{app:metric_details}

This appendix defines every metric reported in the main text and specifies
the exact order in which per-condition values are aggregated into the
dataset- and corpus-level numbers reported in the main paper's Tables 1-3
and Figure 2, \revised{and in Table~\ref{tab:default_objectives}}.

\subsection{Aggregate Metrics and Aggregation Order}
\label{app:metric_aggregation}

For condition \(k\), let
\(\mathcal D_k^{\mathrm{test}}=\{(z_{ki},\widehat z_{ki}):i\in\mathcal I_k^{\mathrm{test}}\}\)
denote the held-out prediction pairs:
\begin{equation}
\small
\begin{aligned}
R_k^2 &= 1-\frac{\sum_{i\in\mathcal I_k^{\mathrm{test}}}(z_{ki}-\widehat z_{ki})^2}{\sum_{i\in\mathcal I_k^{\mathrm{test}}}(z_{ki}-\bar z_k)^2}, \\
\rho_k &= \operatorname{corr}\!\big(\operatorname{rank}(z_{ki}),\operatorname{rank}(\widehat z_{ki})\big),
\end{aligned}
\end{equation}
along with the plain mean absolute error
\(\mathrm{MAE}_k^{\mathrm{overall}}=\frac1{|\mathcal I_k^{\mathrm{test}}|}\sum_i|\widehat z_{ki}-z_{ki}|\).
The regional MAEs and NID are likewise computed once per condition.

\paragraph{Aggregation order.} Metrics were first computed independently
for each experimental condition. Within each dataset and
seed, condition-level metrics were combined using an unweighted arithmetic
mean, so every condition received equal weight regardless of its
number of observed test responses. Dataset-level values were then
macro-averaged across the ten datasets, assigning equal weight to each
dataset regardless of its number of conditions or observations. This
produced one corpus-level value for each random seed, and the final
result was obtained by averaging the five seed-level corpus values. For
\(\Delta\%\)-type columns (relative to MSE), the percentage change
\((M_{\mathrm{method}}-M_{\mathrm{MSE}})/M_{\mathrm{MSE}}\times100\) is
computed from the paired dataset-seed values of the method and MSE (same
dataset, same seed) before the dataset-level macro-average, not from
already-averaged quantities.

\subsection{Many-, Medium-, and Few-Shot Construction}
\label{app:region_weighting}

For condition \(k\), the training response range
\([\min_{i\in\mathcal I_k^{\mathrm{train}}}z_{ki},\max_{i\in\mathcal I_k^{\mathrm{train}}}z_{ki}]\)
is partitioned into \(B=30\) equal-width bins. Let \(n_{k,b}\) denote the
number of training genes whose response falls in bin \(b\). Bin \(b\) is
classified
\begin{equation}
\mathrm{shot}(b) =
\begin{cases}
\text{many}, & n_{k,b}\geq 100,\\
\text{medium}, & 20\leq n_{k,b}<100,\\
\text{few}, & 1\leq n_{k,b}<20,\\
\text{zero}, & n_{k,b}=0,\\
\end{cases}
\end{equation}
Every held-out gene condition pairs \(i\in\mathcal I_k^{\mathrm{val}}\cup\mathcal I_k^{\mathrm{test}}\)
inherits the classification of the training-defined bin containing its true
response \(z_{ki}\). Held-out observations falling in zero-count bins or
outside the training response range are excluded from regional MAEs but
retained in Overall MAE.

\begingroup
\noindent\begin{minipage}{\columnwidth}
\centering
\captionof{table}{Test entries and few-shot test entries per dataset under the default
shot definition, averaged over five seeds.}
\label{tab:few_coverage}
\footnotesize
\begin{tabular}{lrr}
\toprule
Dataset & Test entries & Few-shot entries (\%)\\
\midrule
berry2011 & 14,316 & 460 (3.2\%)\\
brown2006 & 20,244 & 676 (3.3\%)\\
daviskaplan2004 & 25,300 & 214 (0.8\%)\\
ericson2008 & 62,396 & 1,868 (3.0\%)\\
galardini2019 & 33,007 & 880 (2.7\%)\\
guan2020 & 9,074 & 283 (3.1\%)\\
leew2005 & 13,805 & 276 (2.0\%)\\
parsons2006 & 65,563 & 1,876 (2.9\%)\\
vieitez2021 & 87,892 & 2,168 (2.5\%)\\
wong2018 & 38,382 & 1,252 (3.3\%)\\
\bottomrule
\end{tabular}
\par
\end{minipage}
\endgroup
\vspace{2em}

\subsection{Regional MAE and Relative Change}
\label{app:local_errors}

For shot region \(r\in\{\text{many},\text{medium},\text{few}\}\) and
condition \(k\),
\begin{equation}
\scalebox{0.85}{$\displaystyle
\mathrm{MAE}_k^r = \frac{1}{|\{i\in\mathcal I_k^{\mathrm{test}}:\mathrm{shot}(i)=r\}|}\sum_{i:\mathrm{shot}(i)=r}|\widehat z_{ki}-z_{ki}|,
$}
\end{equation}
a plain average absolute error over held-out gene-condition responses assigned to that region.
\(\mathrm{MAE}_k^{\mathrm{overall}}\) is the plain mean absolute error over
all held-out gene-condition responses of condition \(k\), regardless of shot region. Relative
change against MSE is computed as 
\(\Delta\%=(\mathrm{MAE}_{\mathrm{method}}-\mathrm{MAE}_{\mathrm{MSE}})/\mathrm{MAE}_{\mathrm{MSE}}\times100\).

\subsection{Normalized Identity Deviation}
\label{app:nid}

NID quantifies systematic displacement of the \revised{smoothed response-conditioned prediction profile}
from the identity line weighted by response-space coverage.

\paragraph{Central support.} NID is computed only among test genes whose
true response falls within condition \(k\)'s own training-set central
support,
\begin{equation}
\mathcal Z_{k,\mathrm{central}} = \big[Q_{0.01}(Z_k^{\mathrm{train}}),\,Q_{0.99}(Z_k^{\mathrm{train}})\big],
\end{equation}
estimated once from \(\mathcal I_k^{\mathrm{train}}\); genes with
\(z_{ki}\notin\mathcal Z_{k,\mathrm{central}}\) are excluded from the NID
computation for that condition. Every quantity below is restricted to
\(i\in\mathcal I_k^{\mathrm{test}}\) with \(z_{ki}\in\mathcal Z_{k,\mathrm{central}}\).
\revised{Across the ten datasets, this restriction excludes 1.94\% of test entries (0.24\%--2.10\% per dataset), and the zero-count bins excluded from regional MAE contain 0.08\% (0.01\%--0.14\%).}

\paragraph{Test-side integration cells.}
\label{app:test_cells}
Let \(u_{k,1}<\cdots<u_{k,G_k}\) denote the distinct true response values
observed among this restricted test set, with multiplicities \(m_{k,g}\)
(the main paper's Equation 1) and half-gap cell widths \(\ell_{k,g}\) (the
main paper's Equation 2), constructed the same way but over these test-side
response locations. Each width is clipped,
\begin{equation}
\ell_{k,g}\leftarrow\min\{\ell_{k,g},\,c_k\},\;\;
c_k = Q_{0.95}\big(\{\ell_{k,r}^{\mathrm{train}}\}_{r=1}^{R_k}\big),
\end{equation}
by the same training-cell-width 95th-percentile threshold \(c_k\) used by
RSER's response-space allocation (the main paper's Response-Space Allocation
subsection), estimated from \(\mathcal I_k^{\mathrm{train}}\) only. This prevents an
isolated tail response value from dominating the metric.

\paragraph{\revised{Smoothed response-conditioned prediction profile.}} At each distinct location
\(u_{kg}\), let
\(\mathrm{med}_{kg}=\operatorname{median}\{\widehat z_{ki}:z_{ki}=u_{kg}\}\).
A cubic B-spline \(\widehat q_{k,1/2}(z)=\mathbf b(z)^\top\widehat{\boldsymbol\theta}_k\)
is fit by penalized weighted least squares,
\begin{equation}
\resizebox{0.87\linewidth}{!}{$\displaystyle
\widehat{\boldsymbol\theta}_k = \arg\min_{\boldsymbol\theta}\sum_{g=1}^{G_k}\ell_{k,g}\big[\mathrm{med}_{k,g}-\mathbf b(u_{k,g})^\top\boldsymbol\theta\big]^2+\lambda_k\boldsymbol\theta^\top\mathbf P\boldsymbol\theta$}
\end{equation}
with up to 30 interior knots and smoothness \(\lambda_k\) selected by
generalized cross-validation, using the identical spline machinery as
RSER's error profile (Appendix C) but fit to the
per-location \emph{median prediction} rather than a log-transformed
residual.
\revised{The proportion of observed responses whose value repeats within a condition varies across datasets: its median over conditions ranges from 0.1\% (vieitez2021, galardini2019) to 99.9\% (daviskaplan2004). When response values are unique, each \(\mathrm{med}_{k,g}\) is a single prediction, and the fit is a weighted least-squares smoothing of individual predictions.}

\paragraph{NID.} Let
\(\bar u_k^\ell = \sum_g\ell_{k,g}u_{k,g}/\sum_g\ell_{k,g}\) denote the
cell-width-weighted mean response location. Then
\begin{equation}
\mathrm{NID}_k = \frac{\sum_{g=1}^{G_k}\ell_{k,g}\big[\widehat q_{k,1/2}(u_{k,g})-u_{k,g}\big]^2}{\sum_{g=1}^{G_k}\ell_{k,g}\big[\bar u_k^\ell-u_{k,g}\big]^2}.
\end{equation}
\(\mathrm{NID}_k=0\) indicates exact agreement with the identity line over
the evaluated support; \(\mathrm{NID}_k=1\) matches the deviation of a
constant predictor at the response-space mean; \(\mathrm{NID}_k>1\)
indicates greater systematic displacement than this constant reference.



\subsection{Few W/T/L Summary}
\label{app:statistics}

Win/tie/loss against MSE on few-shot MAE (the ``Few W/T/L'' column of
\revised{the main paper's Tables 3 and 4 and of Table~\ref{tab:default_objectives}}) is determined separately for each dataset from
the mean performance across the five random seeds. Specifically, we first
compute the five-seed mean \(\mathrm{MAE}^{\mathrm{few}}\) for each method and
for MSE. A method is counted as a win when its mean few-shot MAE is lower
than that of MSE, as a loss when it is higher, and as a tie when the two
means are equal. The reported W/T/L triple counts these descriptive outcomes
across the ten datasets and does not represent a statistical significance
test.

\subsection{Response-Conditioned Prediction Curve (Main Paper Figure 1)}
\label{app:profile_details}
\label{app:profile_spline}

The main paper's Figure 1 (e-f) visualizes response-conditioned prediction
behavior for one representative dataset \citep{Galardini2019}, pooling
held-out predictions across all \(K=38\) conditions of that dataset and
every completed seed, under the MLP backbone trained with ordinary MSE.

For quantile level \(\tau\in(0,1)\), the conditional prediction quantile is
\(q_\tau(z)=Q_\tau(\widehat Z\mid Z=z)\), represented by a cubic B-spline
\(q_\tau(z)=\mathbf b(z)^\top\boldsymbol\theta_\tau\) (8 interior knots) fit
by penalized quantile regression using the pinball loss
\(\rho_\tau(u)=u\big(\tau-\mathds{1}[u<0]\big)\),
\begin{equation}
\resizebox{0.85\linewidth}{!}{$\displaystyle
\begin{aligned}
\widehat{\boldsymbol\theta}_\tau^{(\lambda)} = \arg\min_{\boldsymbol\theta}\sum_{i}\rho_\tau\big(\widehat z_i-\mathbf b(z_i)^\top\boldsymbol\theta\big)+\lambda\,\boldsymbol\theta^\top\mathbf\Omega\boldsymbol\theta
\end{aligned}
$}
\end{equation}
solved by iteratively reweighted least squares (a Hunter-Lange
majorize-minimize algorithm on the pinball loss), with \(\mathbf\Omega\) a
second-order difference roughness
penalty. The three curves shown use
\(\mathcal T_{0.95}=\{0.025,0.5,0.975\}\) (a 95\% prediction band around the
conditional median), sharing a single smoothing parameter \(\lambda^\ast\)
selected by 5-fold cross-validation of the summed pinball loss across all
three quantile levels jointly, over a log-spaced grid of 8 candidates; all
three curves are then refit on the complete pooled sample using
\(\lambda^\ast\). The three fitted curves are pointwise sorted (rearranged)
at each evaluation grid point to enforce
\(\widehat q_{0.025}(z)\leq\widehat q_{0.5}(z)\leq\widehat q_{0.975}(z)\)
wherever the unconstrained fit would otherwise cross. Curve and band
opacity in the figure are modulated by a Gaussian kernel density estimate
of the pooled true-response distribution (denser regions rendered more
opaquely).

\section{Appendix C: Response-Space Error-Adaptive Reweighting}
\label{app:rser_details}

This appendix gives implementation detail, the complete training algorithm,
the component-variant definitions used in the ablation of
the main paper's Component Analysis subsection, and formal proofs of the allocation
identities stated in the main paper's Allocation Identity subsection, for the
RSER objective defined in the main paper's Method section.
\subsection{RSER Implementation Details}
\label{app:rser_implementation}

All response-dependent quantities used by RSER are estimated separately for
each condition from its training entries only. The notation and core
construction follow Equations 1--14 of the main paper; here we provide the
implementation details omitted from the main text.

\paragraph{Response cells and residual aggregation.}
Distinct training-response values, their multiplicities, and their cell
widths are constructed as in Equations 1--2 of the main paper. Before
computing the baseline allocation in Equation 3, cell widths are clipped at
the condition-specific \(q_{\mathrm{clip}}\)-quantile:
\begin{equation}
\ell_{kr}
\leftarrow
\min\{\ell_{kr},c_k\},\;\;
c_k
=
Q_{q_{\mathrm{clip}}}
\left(\{\ell_{kr}\}_{r=1}^{R_k}\right),
\label{eq:app_clip_width}
\end{equation}
with \(q_{\mathrm{clip}}=0.95\). This prevents isolated tail responses from
receiving disproportionately large response-space allocations.

At each reweighting update, per-gene residuals are first averaged over genes
sharing the same response value, as in Equations 4--5. The error profile is
then fitted to these location-level residuals rather than to individual
genes, preventing frequently repeated response values from dominating the
fit.

\paragraph{Error-profile estimation and weight updates.}
The log-domain error profile in Equations 6--10 is represented using a cubic
B-spline with up to 30 interior knots and a second-order finite-difference
penalty. At each reweighting update, the smoothing parameter is selected by
generalized cross-validation over 13 logarithmically spaced values in
\([10^{-3},10^{3}]\).
The resulting profile is combined with the response-space allocation
according to Equations 11--13. Weights are recomputed independently for
every condition at each reweighting update and are treated as constants
during the subsequent gradient update through the stop-gradient operator.

\paragraph{Joint training and warm-up.}
Because one model jointly predicts all \(K\) conditions, the condition-wise
RSER losses are averaged:
\begin{equation}
\mathcal L^{(s)}(\boldsymbol\theta)
=
\frac{1}{K}\sum_{k=1}^{K}\mathcal L_k^{(s)}(\boldsymbol\theta).
\label{eq:app_joint_loss}
\end{equation}

RSER is initialized by training the model with ordinary MSE for
\(E_{\mathrm{warm}}=60\) epochs. The initial error profiles are fitted from
the residuals of this warm-up checkpoint, after which dynamic reweighting
begins. Early-stopping patience is counted from the start of the
reweighting stage. After warm-up, the condition-specific error profiles and sample 
weights are recomputed at the beginning of every training epoch.

\subsection{Training Algorithm}
\label{app:rser_algorithm}

Algorithm~\ref{alg:rser} summarizes RSER training for one dataset,
backbone, and random seed.

\begin{algorithm}[h]
\caption{Response-Space Error-Adaptive Reweighting}
\label{alg:rser}
\begin{algorithmic}[1]
\REQUIRE Training entries
\(\{(\mathbf x_i,z_{ki}):i\in\mathcal I_k^{\mathrm{train}}\}_{k=1}^{K}\);
model \(f(\cdot;\boldsymbol\theta)\); warm-up length
\(E_{\mathrm{warm}}\); update interval \(E_{\mathrm{update}}\)

\STATE Construct the response cells and baseline allocations
\(a_{ki}\) for every condition \(k\)

\STATE Initialize \(\boldsymbol\theta\)

\FOR{\(e=1,\ldots,E_{\mathrm{warm}}\)}
    \STATE Update \(\boldsymbol\theta\) using the condition-macro-averaged MSE
\ENDFOR

\FOR{each post-warm-up epoch \(e=1,2,\ldots\)}
    \IF{\(e\) is a reweighting epoch}
        \FOR{\(k=1,\ldots,K\)}
            \STATE Compute training residuals and aggregate them by response
            location
            \STATE Fit the log-domain error profile
            \(\widehat d_k(z)\)
            \STATE Compute and normalize the RSER weights
            \(w_{ki}\)
        \ENDFOR
    \ENDIF

    \STATE Update \(\boldsymbol\theta\) using the joint weighted objective
    in Equation~\eqref{eq:app_joint_loss}, treating \(w_{ki}\) as
    stop-gradient

    \STATE At each validation epoch, evaluate the validation criterion and
    update early stopping
\ENDFOR

\RETURN Best validation checkpoint
\end{algorithmic}
\end{algorithm}

\subsection{Component Variants}
\label{app:rser_variants}

The component analysis varies the two multiplicative factors of the
unnormalized RSER weight:
\begin{equation}
\widetilde w_{ki}^{(s)}
=
\underbrace{a_{ki}}_{\text{response-space allocation}}
\cdot
\underbrace{r_{ki}^{(s)}}_{\text{residual-adaptive term}}.
\end{equation}
The residual-adaptive term is
\begin{equation}
r_{ki}^{(s)}
=
\widehat d_k^{(s)}(z_{ki})+\epsilon_k^{(s)}.
\end{equation}
Here \(a_{ki}\) is fixed (the response-space allocation), while
\(r_{ki}^{(s)}\) is recomputed at every reweighting update.

\begin{table}[t]
\centering
\caption{Definitions of the RSER component variants used in the component
ablation of the main paper's Table 2.}
\label{tab:rser_variants}
\footnotesize
\setlength{\tabcolsep}{1pt}
\begin{tabular}{lll}
\toprule
Variant & Unnormalized weight & Update rule \\
\midrule
Error-only
& \(r_{ki}^{(s)}\)
& Dynamic \\

Response-space only
& \(a_{ki}\)
& Fixed \\

Static RSER
& \(a_{ki}r_{ki}^{(1)}\)
& Fixed after warm-up \\

Unsmoothed RSER
& \(a_{ki}[e_{ki}^{(s)}+\epsilon_k^{(s)}]\)
& Dynamic \\

RSER
& \(a_{ki}r_{ki}^{(s)}\)
& Dynamic \\
\bottomrule
\end{tabular}
\end{table}

Error-only removes the response-space allocation. Response-space only
retains the allocation but does not depend on model residuals and therefore
requires no MSE warm-up. Static RSER fits the complete weight once after
warm-up and then freezes it. Unsmoothed RSER replaces the location-averaged
spline profile with the raw per-gene residual, thereby removing both
location aggregation and error-profile smoothing. All remaining training
and optimization settings are held fixed across variants.

\subsection{Proofs of the RSER Weighting Identities}
\label{app:rser_proofs}

We provide proofs of the three weighting identities stated in the main
paper. Fix a condition \(k\) and a reweighting update \(s\). For each
distinct training-response location \(u_{kr}\), we have
\(
\mathcal I_{kr}
=
\left\{
i\in\mathcal I_k^{\mathrm{train}}
:
z_{ki}=u_{kr}
\right\}\),
and 
\(
|\mathcal I_{kr}|=m_{kr}.
\)
Define the error-adaptation factor at \(u_{kr}\) as
\begin{equation}
\phi_{kr}^{(s)}
=
\widehat d_k^{(s)}(u_{kr})
+
\epsilon_k^{(s)}.
\label{eq:app_error_factor}
\end{equation}
Because \(\epsilon_k^{(s)}\) is defined once per condition and update, it is
shared across all response locations within condition \(k\).

For every training observation \(i\in\mathcal I_{kr}\), the baseline
response-space allocation and unnormalized RSER weight are
\begin{equation}
a_{ki}
=
\frac{\ell_{kr}}{m_{kr}},
\qquad
\widetilde w_{ki}^{(s)}
=
\frac{\ell_{kr}}{m_{kr}}
\phi_{kr}^{(s)}.
\label{eq:app_individual_weight}
\end{equation}
Summing over all \(m_{kr}\) observations at response location \(u_{kr}\)
gives its total unnormalized allocation:
\begin{align}
\widetilde W_{kr}^{(s)}
&=
\sum_{i\in\mathcal I_{kr}}
\widetilde w_{ki}^{(s)}
\\
&=
m_{kr}
\frac{\ell_{kr}}{m_{kr}}
\phi_{kr}^{(s)}
\\
&=
\ell_{kr}\phi_{kr}^{(s)}.
\label{eq:app_location_allocation}
\end{align}
Thus, the multiplicity \(m_{kr}\) determines how the location-level
allocation is divided among observations, but cancels from the total
allocation assigned to that response location.

For later use, define the condition-specific normalization constant
\begin{equation}
S_k^{(s)}
=
\sum_{r=1}^{R_k}
\widetilde W_{kr}^{(s)}
=
\sum_{r=1}^{R_k}
\ell_{kr}\phi_{kr}^{(s)}.
\label{eq:app_normalizer}
\end{equation}
The normalized sample weight is therefore
\begin{equation}
w_{ki}^{(s)}
=
\frac{\widetilde w_{ki}^{(s)}}{S_k^{(s)}}
=
\frac{
\ell_{kr}\phi_{kr}^{(s)}
}{
m_{kr}S_k^{(s)}
},
\qquad
i\in\mathcal I_{kr}.
\label{eq:app_normalized_weight}
\end{equation}

\subsubsection{Equal allocation for equal response-space coverage.}

Let \(\mathcal R_1\) and \(\mathcal R_2\) be two sets of response
locations such that the fitted error profile takes the same constant value
\(c_d\) over their union:
\begin{equation}
\widehat d_k^{(s)}(u_{kr}) = c_d,
\qquad
r \in \mathcal R_1 \cup \mathcal R_2.
\end{equation}
Because the stabilizing floor \(\epsilon_k^{(s)}\) is shared across all
response locations within condition \(k\), the error-adaptation factor is
the same constant
\begin{equation}
c_\phi = c_d + \epsilon_k^{(s)}
\end{equation}
for every \(r \in \mathcal R_1 \cup \mathcal R_2\).

By Equation~\eqref{eq:app_location_allocation}, the total unnormalized
allocation assigned to response location \(u_{kr}\) is
\begin{equation}
\widetilde W_{kr}^{(s)}
=
\ell_{kr} c_\phi.
\end{equation}
Therefore, for \(j\in\{1,2\}\),
\begin{equation}
\sum_{r\in\mathcal R_j}
\widetilde W_{kr}^{(s)}
=
c_\phi
\sum_{r\in\mathcal R_j}
\ell_{kr}.
\end{equation}
Taking the ratio of the two total allocations gives
\begin{equation}
\frac{
\sum_{r\in\mathcal R_1}\widetilde W_{kr}^{(s)}
}{
\sum_{r\in\mathcal R_2}\widetilde W_{kr}^{(s)}
}
=
\frac{
\sum_{r\in\mathcal R_1}\ell_{kr}
}{
\sum_{r\in\mathcal R_2}\ell_{kr}
}.
\label{eq:equal_coverage_allocation}
\end{equation}

Hence, when the fitted error profile is constant across the two sets, their
total allocation is proportional to the numerical response-space coverage
they represent. In particular, sets with equal total coverage receive equal
optimization budgets, regardless of the numbers of observations they
contain.

\subsubsection{Invariance to exact sample replication.}

Fix a response location \(u_{kr}\), and suppose that each of its
\(m_{kr}\) observations is replicated \(q\) times:
\begin{equation}
m_{kr}(q)=qm_{kr},
\qquad
q\in\mathbb N_{+}.
\end{equation}
Holding the fitted error profile and adaptive floor fixed, the
error-adaptation factor \(\phi_{kr}^{(s)}\) is unchanged. Each replicated
copy therefore receives
\begin{equation}
\widetilde w_{ki}^{(s)}(q)
=
\frac{\ell_{kr}}{qm_{kr}}\phi_{kr}^{(s)}
=
\frac{1}{q}\widetilde w_{ki}^{(s)}(1).
\label{eq:app_replicated_sample_weight}
\end{equation}
Summing over all \(qm_{kr}\) copies gives
\begin{align}
\widetilde W_{kr}^{(s)}(q)
&=
qm_{kr}
\frac{\ell_{kr}}{qm_{kr}}
\phi_{kr}^{(s)}
\\
&=
\ell_{kr}\phi_{kr}^{(s)}
\\
&=
\widetilde W_{kr}^{(s)}(1).
\label{eq:app_replication_invariance}
\end{align}
Thus, exact replication leaves the total allocation represented by the
response-space cell unchanged and only divides it among more identical
observations.

\subsubsection{Recovery of the baseline allocation under uniform error.}

Suppose the fitted error profile is constant across the complete training
response range:
\begin{equation}
\widehat d_k^{(s)}(z)
=
c_d
\qquad
\text{for all training-response locations }z.
\label{eq:app_uniform_error_profile}
\end{equation}
Since the adaptive floor is independent of response location, the
error-adaptation factor is the same positive constant for every training
observation:
\begin{equation}
\phi_{kr}^{(s)}
=
c_d+\epsilon_k^{(s)}
=
c_\phi>0.
\label{eq:app_uniform_error_factor}
\end{equation}
The unnormalized RSER weight then becomes
\begin{equation}
\widetilde w_{ki}^{(s)}
=
a_{ki}c_\phi.
\end{equation}
Normalizing within condition \(k\) gives
\begin{align}
w_{ki}^{(s)}
&=
\frac{
a_{ki}c_\phi
}{
\displaystyle
\sum_{j\in\mathcal I_k^{\mathrm{train}}}
a_{kj}c_\phi
}
\\
&=
\frac{
a_{ki}
}{
\displaystyle
\sum_{j\in\mathcal I_k^{\mathrm{train}}}
a_{kj}
}.
\label{eq:app_baseline_recovery}
\end{align}
The shared error-adaptation factor \(c_\phi\) cancels between the numerator
and denominator. Therefore, when fitted prediction error is uniform across
the response range, the normalized RSER weights coincide exactly with the
normalized baseline response-space allocation. RSER consequently introduces
no additional error-dependent regional redistribution.

\section{Appendix D: Complete Quantitative Results}
\label{app:complete_benchmark}

This appendix provides per-dataset and per-backbone breakdowns supporting the main-text results; each table caption indicates the corresponding main-text figure or table. 
The central observation is RSER improves few-shot MAE in most dataset-backbone and dataset-representation combinations.
\revised{Table~\ref{tab:default_objectives} reports the comparison of training objectives under the default hyperparameter range.}
\revised{Paired by dataset and seed, the few-shot improvement of RSER over Balanced MSE, LDS, and SERA is significant at the 95\% confidence level across the ten datasets, and RSER has the lower few-shot MAE on all ten datasets in each comparison.}
Table~\ref{tab:aggregate_masks_regional_numeric} quantifies the few-/many-shot MAE disparity underlying Figure 2 for every dataset and backbone.
Table~\ref{tab:objective_per_dataset_mae} shows that the few-shot improvement of RSER (\revised{Table~\ref{tab:default_objectives}}) is lower few-shot MAE in all ten MLP dataset comparisons, although its magnitude varies.
Table~\ref{tab:complete_ablations_per_dataset} presents the per-dataset component ablations (the main paper's Table 2), confirming that response-space allocation drives few-shot gains, while residual adaptation and smoothing regulate the associated trade-off.
Table~\ref{tab:crossarch_per_dataset} extends the cross-architecture comparison (the main paper's Table 3) to the per-dataset level for the three non-MLP backbones.
Table~\ref{tab:representation_robustness_per_dataset} provides the per-dataset results underlying the representation-transfer analysis (the main paper's Table 4).

\begin{table*}[t]
\centering
\caption{Comparison of training objectives under the default hyperparameter range, MLP backbone,
across ten yeast gene-deletion phenotype datasets. Regional and overall columns report MAE
changes relative to MSE. $\pm$ is the standard deviation across the ten dataset-level means.
Few W/T/L summarizes dataset-level comparisons on few-shot MAE.}
\label{tab:default_objectives}
\footnotesize
\setlength{\tabcolsep}{2.6pt}
\begin{tabular}{lccccccccc}
\toprule
Objective
& Many $\Delta\%$ $\downarrow$
& Medium $\Delta\%$ $\downarrow$
& Few $\Delta\%$ $\downarrow$
& Overall $\Delta\%$ $\downarrow$
& NID $\downarrow$
& $R^2$ $\uparrow$
& Spearman $\rho$ $\uparrow$
& Few W/T/L\\
\midrule
MSE & 0.0 & 0.0 & 0.0 & 0.0 & 0.391 $\pm$ 0.157 & \textbf{0.367 $\pm$ 0.170} & \textbf{0.499 $\pm$ 0.149} & --\\
LDS & +16.4 $\pm$ 7.0 & +1.1 $\pm$ 3.8 & -3.2 $\pm$ 2.9 & +11.1 $\pm$ 4.2 & 0.392 $\pm$ 0.162 & 0.266 $\pm$ 0.194 & 0.437 $\pm$ 0.150 & 9/0/1\\
SERA & +22.7 $\pm$ 2.9 & -2.3 $\pm$ 3.0 & -3.8 $\pm$ 4.1 & +15.6 $\pm$ 4.0 & 0.361 $\pm$ 0.163 & 0.222 $\pm$ 0.182 & 0.450 $\pm$ 0.139 & 8/0/2\\
Balanced MSE & \textbf{+9.9 $\pm$ 3.6} & -3.6 $\pm$ 2.1 & -2.6 $\pm$ 2.0 & \textbf{+5.8 $\pm$ 1.4} & 0.351 $\pm$ 0.154 & 0.325 $\pm$ 0.178 & 0.495 $\pm$ 0.142 & 10/0/0\\
\textbf{RSER} & +21.9 $\pm$ 7.0 & \textbf{-3.7 $\pm$ 3.0} & \textbf{-7.6 $\pm$ 2.1} & +14.0 $\pm$ 2.9 & \textbf{0.343 $\pm$ 0.149} & 0.240 $\pm$ 0.185 & 0.453 $\pm$ 0.133 & \textbf{10/0/0}\\
\bottomrule
\end{tabular}
\end{table*}

\revised{\paragraph{Functional modules in Figure 3.} For each dataset, a gene is called few-shot
if its test observations fall in the few-shot region more often than the dataset base rate
(one-sided exact binomial test, at least three observations, Benjamini--Hochberg FDR $<0.05$
within the dataset), which gives 121--480 genes per dataset. The background is all genes with
at least one measured value in that dataset (2,853--4,453 genes). GO Biological Process terms
are taken from SGD direct annotations and restricted to terms with at least three annotated
genes. Over-representation is tested with one-sided Fisher's exact tests (Benjamini--Hochberg
FDR $<0.05$ within each dataset). Significant terms whose gene sets have a Jaccard similarity
of at least 0.25 are connected, and the connected components form 93 modules; the main
paper's Figure 3 shows the ten modules with the most pooled few-shot observations. RSER
reduces pooled few-shot MAE in the translation module by 14.3\% (95\% CI 8.6\%--19.1\%,
crossed gene--dataset bootstrap), improving 6 of 7 datasets and 88 of 108 genes; leaving out
any one dataset gives 12.0\%--15.2\%.}

\section{Appendix E: Sensitivity and Robustness}
\label{app:sensitivity}

This appendix sweeps two of RSER's hyperparameters, which are the response-cell
clipping quantile \(q_{\mathrm{clip}}\) and the warm-up duration
\(E_{\mathrm{warm}}\). All sweeps below use the MLP backbone
with every other hyperparameter held at its default value, macro-averaged
over the ten datasets (5-seed mean \(\pm\) SD across datasets).
\revised{It also evaluates alternative shot definitions (Table~\ref{tab:bins}) and isolated extreme training labels (Table~\ref{tab:outlier}).}

\begingroup
\noindent\begin{minipage}{\columnwidth}
\centering
\captionof{table}{Sensitivity of RSER to two of its hyperparameters, the
response-cell clipping quantile \(q_{\mathrm{clip}}\) and the warm-up
duration \(E_{\mathrm{warm}}\). Entries are mean \(\pm\) SD across the ten
datasets.}
\label{tab:app_sensitivity}
\small
\setlength{\tabcolsep}{1.8pt}
\begin{tabular}{llccc}
\toprule
Parameter & Value & Few MAE \(\downarrow\) & NID \(\downarrow\) & \(R^2\) \(\uparrow\) \\
\midrule
\multirow{5}{*}{\(q_{\mathrm{clip}}\)}
& 0.80 & 1.715 $\pm$ 0.585 & 0.351 $\pm$ 0.153 & \textbf{0.244 $\pm$ 0.192} \\
& 0.90 & 1.695 $\pm$ 0.583 & 0.349 $\pm$ 0.157 & 0.196 $\pm$ 0.200 \\
& 0.95 & 1.680 $\pm$ 0.588 & \textbf{0.343 $\pm$ 0.149} & 0.240 $\pm$ 0.185 \\
& 0.99 & \textbf{1.672 $\pm$ 0.597} & 0.395 $\pm$ 0.178 & 0.114 $\pm$ 0.202 \\
\midrule
\multirow{3}{*}{\(E_{\mathrm{warm}}\)}
& 30 & 1.708 $\pm$ 0.587 & 0.367 $\pm$ 0.161 & 0.149 $\pm$ 0.218 \\
& 60 & 1.680 $\pm$ 0.588 & \textbf{0.343 $\pm$ 0.149} & \textbf{0.240 $\pm$ 0.185} \\
& \textbf{120} & \textbf{1.645 $\pm$ 0.561} & 0.345 $\pm$ 0.150 & 0.222 $\pm$ 0.196 \\
\bottomrule
\end{tabular}
\par
\end{minipage}
\endgroup
\vspace{2em}

\begingroup
\noindent\begin{minipage}{\columnwidth}
\centering
\captionof{table}{Few-shot MAE change (\%) relative to MSE under alternative shot
definitions, MLP backbone, configurations of Table~\ref{tab:default_objectives}. Each row
changes either the number of equal-width bins (default 30) or the few-shot threshold
(default fewer than 20 training observations); all other evaluation rules are unchanged.
Few count is the median / minimum number of few-shot test entries across the ten datasets.}
\label{tab:bins}
\footnotesize
\setlength{\tabcolsep}{2.5pt}
\begin{tabular}{lccccc}
\toprule
Setting & Few count & RSER & Balanced MSE & LDS & SERA\\
\midrule
20 bins & 537/183 & \textbf{-7.54} & -2.37 & -3.52 & -3.48\\
30 bins & 778/214 & \textbf{-7.60} & -2.63 & -3.24 & -3.76\\
50 bins & 1224/212 & \textbf{-7.23} & -3.38 & -2.62 & -3.78\\
Few $<$ 10 & 386/72 & \textbf{-7.92} & -1.93 & -3.67 & -3.28\\
Few $<$ 50 & 1741/582 & \textbf{-6.57} & -3.18 & -2.07 & -3.26\\
\bottomrule
\end{tabular}
\par
\end{minipage}
\endgroup
\vspace{2em}

\begingroup
\noindent\begin{minipage}{\columnwidth}
\centering
\captionof{table}{Robustness to isolated extreme training labels, MLP backbone. In each
condition, 0.5\% or 1\% of the training labels are replaced with isolated values placed
1.5--3 interquartile ranges outside the training range; validation and test labels and the
shot regions are unchanged. Values are MAE changes (\%) relative to
MSE trained on the same labels, averaged over ten datasets and five seeds. RSER
hyperparameters are selected on the validation split within the ranges of
Table~\ref{tab:app_hyperparams}.}
\label{tab:outlier}
\footnotesize
\setlength{\tabcolsep}{1.6pt}
\begin{tabular}{lcccc}
\toprule
& \multicolumn{2}{c}{0.5\% corrupted} & \multicolumn{2}{c}{1\% corrupted}\\
\cmidrule(lr){2-3}\cmidrule(lr){4-5}
Method & Few $\Delta\%$ $\downarrow$ & Overall $\Delta\%$ & Few $\Delta\%$ $\downarrow$ & Overall $\Delta\%$\\
\midrule
Balanced MSE & -4.52 & +7.59 & -5.17 & +9.98\\
LDS & +9.85 & +33.70 & +17.40 & +45.77\\
SERA & -2.11 & +21.36 & +0.04 & +23.54\\
RSER & \textbf{-7.94} & +10.75 & \textbf{-7.10} & +10.19\\
\bottomrule
\end{tabular}
\par
\end{minipage}
\endgroup
\vspace{2em}

\begin{table*}[t]
\centering
\caption{Complete regional-disparity table under ordinary MSE training,
underlying the main paper's Figure 2 claim that few-shot MAE is
$1.3\times$--$8.8\times$ larger than many-shot MAE:
Many/Medium/Few/Overall MAE (natural scale, mean $\pm$ SD over five
seeds); the few-to-many MAE ratio, NID, and $R^2$ are dimensionless, for
all ten datasets and all four
backbones. The smallest few/many ratio in the panel is $1.327\times$
(daviskaplan2004, AttentionPool) and the largest is $8.764\times$
(berry2011, Hypergraph).}
\label{tab:aggregate_masks_regional_numeric}
\scriptsize
\setlength{\tabcolsep}{2.2pt}
\resizebox{\textwidth}{!}{%
\begin{tabular}{llccccccc}
\toprule
Dataset & Backbone & Many MAE $\downarrow$ & Medium MAE $\downarrow$ & Few MAE $\downarrow$ & Overall MAE $\downarrow$ & Few/Many $\downarrow$ & NID $\downarrow$ & $R^2$ $\uparrow$\\
\midrule
\multirow{4}{*}{vieitez2021}
 & MLP & 0.429$\pm$0.001 & 1.008$\pm$0.012 & 1.934$\pm$0.035 & 0.514$\pm$0.001 & 4.503$\times$ & 0.332$\pm$0.003 & 0.433$\pm$0.004\\
 & AttentionPool & 0.428$\pm$0.002 & 0.925$\pm$0.008 & 1.770$\pm$0.039 & 0.502$\pm$0.002 & 4.132$\times$ & 0.271$\pm$0.005 & 0.455$\pm$0.004\\
 & GAT & 0.505$\pm$0.004 & 1.554$\pm$0.018 & 2.863$\pm$0.026 & 0.651$\pm$0.004 & 5.671$\times$ & 0.793$\pm$0.016 & 0.113$\pm$0.008\\
 & Hypergraph & 0.515$\pm$0.006 & 1.628$\pm$0.006 & 3.056$\pm$0.014 & 0.672$\pm$0.006 & 5.935$\times$ & 0.881$\pm$0.009 & 0.054$\pm$0.012\\
\midrule
\multirow{4}{*}{parsons2006}
 & MLP & 0.492$\pm$0.003 & 1.218$\pm$0.008 & 2.316$\pm$0.033 & 0.608$\pm$0.002 & 4.708$\times$ & 0.485$\pm$0.003 & 0.230$\pm$0.010\\
 & AttentionPool & 0.498$\pm$0.003 & 1.187$\pm$0.018 & 2.149$\pm$0.044 & 0.605$\pm$0.002 & 4.315$\times$ & 0.437$\pm$0.005 & 0.232$\pm$0.009\\
 & GAT & 0.482$\pm$0.005 & 1.553$\pm$0.017 & 3.057$\pm$0.021 & 0.653$\pm$0.005 & 6.337$\times$ & 0.802$\pm$0.007 & 0.079$\pm$0.012\\
 & Hypergraph & 0.484$\pm$0.005 & 1.606$\pm$0.008 & 3.226$\pm$0.024 & 0.664$\pm$0.003 & 6.669$\times$ & 0.872$\pm$0.010 & 0.045$\pm$0.003\\
\midrule
\multirow{4}{*}{ericson2008}
 & MLP & 0.351$\pm$0.001 & 0.742$\pm$0.002 & 1.317$\pm$0.027 & 0.423$\pm$0.001 & 3.753$\times$ & 0.181$\pm$0.003 & 0.622$\pm$0.005\\
 & AttentionPool & 0.348$\pm$0.002 & 0.683$\pm$0.007 & 1.176$\pm$0.019 & 0.410$\pm$0.003 & 3.379$\times$ & 0.136$\pm$0.003 & 0.641$\pm$0.006\\
 & GAT & 0.471$\pm$0.006 & 1.339$\pm$0.030 & 2.334$\pm$0.036 & 0.622$\pm$0.007 & 4.957$\times$ & 0.655$\pm$0.033 & 0.222$\pm$0.016\\
 & Hypergraph & 0.496$\pm$0.007 & 1.509$\pm$0.015 & 2.851$\pm$0.052 & 0.678$\pm$0.009 & 5.746$\times$ & 0.865$\pm$0.025 & 0.070$\pm$0.020\\
\midrule
\multirow{4}{*}{wong2018}
 & MLP & 0.395$\pm$0.004 & 0.960$\pm$0.016 & 1.446$\pm$0.031 & 0.559$\pm$0.006 & 3.664$\times$ & 0.564$\pm$0.007 & 0.186$\pm$0.015\\
 & AttentionPool & 0.390$\pm$0.007 & 0.913$\pm$0.017 & 1.357$\pm$0.033 & 0.542$\pm$0.004 & 3.479$\times$ & 0.478$\pm$0.022 & 0.218$\pm$0.021\\
 & GAT & 0.405$\pm$0.020 & 1.116$\pm$0.017 & 1.754$\pm$0.040 & 0.611$\pm$0.014 & 4.334$\times$ & 0.911$\pm$0.037 & 0.084$\pm$0.015\\
 & Hypergraph & 0.457$\pm$0.020 & 1.127$\pm$0.014 & 1.819$\pm$0.040 & 0.654$\pm$0.012 & 3.984$\times$ & 0.995$\pm$0.016 & 0.032$\pm$0.005\\
\midrule
\multirow{4}{*}{galardini2019}
 & MLP & 0.434$\pm$0.002 & 0.973$\pm$0.018 & 1.885$\pm$0.047 & 0.519$\pm$0.002 & 4.346$\times$ & 0.338$\pm$0.001 & 0.406$\pm$0.009\\
 & AttentionPool & 0.431$\pm$0.002 & 0.879$\pm$0.010 & 1.679$\pm$0.033 & 0.503$\pm$0.002 & 3.892$\times$ & 0.254$\pm$0.008 & 0.434$\pm$0.007\\
 & GAT & 0.489$\pm$0.004 & 1.518$\pm$0.020 & 2.815$\pm$0.025 & 0.640$\pm$0.007 & 5.757$\times$ & 0.788$\pm$0.021 & 0.120$\pm$0.015\\
 & Hypergraph & 0.502$\pm$0.006 & 1.585$\pm$0.018 & 3.061$\pm$0.063 & 0.665$\pm$0.006 & 6.101$\times$ & 0.883$\pm$0.020 & 0.054$\pm$0.007\\
\midrule
\multirow{4}{*}{daviskaplan2004}
 & MLP & 0.438$\pm$0.004 & 0.566$\pm$0.015 & 0.653$\pm$0.073 & 0.450$\pm$0.004 & 1.489$\times$ & 0.134$\pm$0.010 & 0.603$\pm$0.005\\
 & AttentionPool & 0.424$\pm$0.002 & 0.493$\pm$0.006 & 0.563$\pm$0.056 & 0.431$\pm$0.002 & 1.327$\times$ & 0.087$\pm$0.010 & 0.634$\pm$0.005\\
 & GAT & 0.550$\pm$0.009 & 1.057$\pm$0.043 & 1.264$\pm$0.046 & 0.596$\pm$0.011 & 2.296$\times$ & 0.558$\pm$0.061 & 0.272$\pm$0.030\\
 & Hypergraph & 0.590$\pm$0.012 & 1.323$\pm$0.011 & 1.595$\pm$0.070 & 0.658$\pm$0.010 & 2.702$\times$ & 0.939$\pm$0.021 & 0.119$\pm$0.016\\
\midrule
\multirow{4}{*}{brown2006}
 & MLP & 0.484$\pm$0.004 & 1.201$\pm$0.020 & 2.246$\pm$0.040 & 0.618$\pm$0.006 & 4.639$\times$ & 0.574$\pm$0.013 & 0.166$\pm$0.008\\
 & AttentionPool & 0.497$\pm$0.005 & 1.147$\pm$0.019 & 2.068$\pm$0.056 & 0.617$\pm$0.004 & 4.156$\times$ & 0.490$\pm$0.017 & 0.159$\pm$0.016\\
 & GAT & 0.440$\pm$0.006 & 1.409$\pm$0.020 & 2.638$\pm$0.088 & 0.616$\pm$0.002 & 5.997$\times$ & 0.817$\pm$0.014 & 0.127$\pm$0.012\\
 & Hypergraph & 0.447$\pm$0.005 & 1.455$\pm$0.023 & 2.903$\pm$0.047 & 0.636$\pm$0.003 & 6.499$\times$ & 0.914$\pm$0.016 & 0.064$\pm$0.016\\
\midrule
\multirow{4}{*}{berry2011}
 & MLP & 0.415$\pm$0.005 & 1.236$\pm$0.032 & 2.614$\pm$0.068 & 0.554$\pm$0.004 & 6.304$\times$ & 0.552$\pm$0.020 & 0.185$\pm$0.010\\
 & AttentionPool & 0.426$\pm$0.003 & 1.206$\pm$0.017 & 2.420$\pm$0.010 & 0.556$\pm$0.005 & 5.679$\times$ & 0.469$\pm$0.015 & 0.166$\pm$0.022\\
 & GAT & 0.378$\pm$0.014 & 1.498$\pm$0.049 & 3.088$\pm$0.212 & 0.561$\pm$0.016 & 8.168$\times$ & 0.805$\pm$0.051 & 0.104$\pm$0.044\\
 & Hypergraph & 0.389$\pm$0.009 & 1.548$\pm$0.033 & 3.412$\pm$0.055 & 0.585$\pm$0.007 & 8.764$\times$ & 0.929$\pm$0.032 & 0.037$\pm$0.008\\
\midrule
\multirow{4}{*}{leew2005}
 & MLP & 0.458$\pm$0.005 & 1.167$\pm$0.027 & 2.147$\pm$0.161 & 0.541$\pm$0.009 & 4.682$\times$ & 0.434$\pm$0.020 & 0.372$\pm$0.024\\
 & AttentionPool & 0.462$\pm$0.004 & 1.056$\pm$0.013 & 1.871$\pm$0.170 & 0.530$\pm$0.004 & 4.051$\times$ & 0.336$\pm$0.012 & 0.398$\pm$0.019\\
 & GAT & 0.462$\pm$0.006 & 1.600$\pm$0.033 & 2.732$\pm$0.173 & 0.585$\pm$0.007 & 5.919$\times$ & 0.794$\pm$0.024 & 0.235$\pm$0.034\\
 & Hypergraph & 0.479$\pm$0.005 & 1.687$\pm$0.018 & 3.290$\pm$0.149 & 0.621$\pm$0.010 & 6.865$\times$ & 0.878$\pm$0.009 & 0.063$\pm$0.035\\
\midrule
\multirow{4}{*}{guan2020}
 & MLP & 0.401$\pm$0.005 & 0.869$\pm$0.008 & 1.526$\pm$0.088 & 0.483$\pm$0.003 & 3.800$\times$ & 0.312$\pm$0.012 & 0.466$\pm$0.013\\
 & AttentionPool & 0.410$\pm$0.004 & 0.784$\pm$0.023 & 1.336$\pm$0.097 & 0.475$\pm$0.005 & 3.259$\times$ & 0.241$\pm$0.013 & 0.479$\pm$0.024\\
 & GAT & 0.440$\pm$0.008 & 1.377$\pm$0.022 & 2.276$\pm$0.078 & 0.589$\pm$0.011 & 5.170$\times$ & 0.703$\pm$0.032 & 0.234$\pm$0.030\\
 & Hypergraph & 0.471$\pm$0.011 & 1.549$\pm$0.060 & 2.855$\pm$0.116 & 0.649$\pm$0.012 & 6.067$\times$ & 0.907$\pm$0.043 & 0.024$\pm$0.045\\
\bottomrule
\end{tabular}%
}
\end{table*}

\begin{table*}[t]
\centering
\caption{Complete per-dataset objective comparison, MLP backbone,
underlying \revised{Table~\ref{tab:default_objectives}}: Many/Medium/Few/Overall
MAE (natural scale), together with NID, $R^2$, and Spearman
$\rho$ (dimensionless); mean $\pm$ SD over five seeds throughout.
Bold marks the best value in each column within each dataset.}
\label{tab:objective_per_dataset_mae}
\scriptsize
\setlength{\tabcolsep}{4pt}
\resizebox{\textwidth}{!}{%
\begin{tabular}{llccccccc}
\toprule
Dataset & Objective & Many MAE & Medium MAE & Few MAE & Overall MAE & NID & $R^2$ & $\rho$\\
\midrule
\multirow{5}{*}{vieitez2021}
 & MSE & \textbf{0.429$\pm$0.001} & 1.008$\pm$0.012 & 1.934$\pm$0.035 & \textbf{0.514$\pm$0.001} & 0.332$\pm$0.003 & \textbf{0.433$\pm$0.004} & \textbf{0.585$\pm$0.001}\\
 & LDS & 0.531$\pm$0.004 & 1.056$\pm$0.008 & 1.810$\pm$0.043 & 0.605$\pm$0.003 & 0.356$\pm$0.002 & 0.269$\pm$0.005 & 0.466$\pm$0.004\\
 & SERA & 0.522$\pm$0.003 & \textbf{0.942$\pm$0.015} & 1.779$\pm$0.040 & 0.587$\pm$0.003 & \textbf{0.279$\pm$0.004} & 0.309$\pm$0.007 & 0.531$\pm$0.004\\
 & Balanced MSE & 0.460$\pm$0.002 & 0.976$\pm$0.013 & 1.922$\pm$0.046 & 0.539$\pm$0.002 & 0.304$\pm$0.007 & 0.393$\pm$0.006 & 0.570$\pm$0.004\\
 & RSER & 0.542$\pm$0.003 & 0.968$\pm$0.012 & \textbf{1.770$\pm$0.035} & 0.606$\pm$0.003 & 0.287$\pm$0.006 & 0.269$\pm$0.007 & 0.506$\pm$0.003\\
\midrule
\multirow{5}{*}{parsons2006}
 & MSE & \textbf{0.492$\pm$0.003} & 1.218$\pm$0.008 & 2.316$\pm$0.033 & \textbf{0.608$\pm$0.002} & 0.485$\pm$0.003 & \textbf{0.230$\pm$0.010} & \textbf{0.396$\pm$0.002}\\
 & LDS & 0.577$\pm$0.002 & 1.274$\pm$0.017 & 2.269$\pm$0.034 & 0.686$\pm$0.001 & 0.508$\pm$0.006 & 0.069$\pm$0.013 & 0.306$\pm$0.004\\
 & SERA & 0.615$\pm$0.002 & 1.200$\pm$0.018 & 2.211$\pm$0.042 & 0.711$\pm$0.001 & 0.451$\pm$0.007 & 0.035$\pm$0.011 & 0.345$\pm$0.001\\
 & Balanced MSE & 0.524$\pm$0.002 & 1.195$\pm$0.019 & 2.279$\pm$0.030 & 0.632$\pm$0.003 & 0.454$\pm$0.006 & 0.193$\pm$0.008 & 0.390$\pm$0.003\\
 & RSER & 0.592$\pm$0.004 & \textbf{1.191$\pm$0.014} & \textbf{2.172$\pm$0.040} & 0.688$\pm$0.004 & \textbf{0.429$\pm$0.004} & 0.075$\pm$0.012 & 0.358$\pm$0.005\\
\midrule
\multirow{5}{*}{ericson2008}
 & MSE & \textbf{0.351$\pm$0.001} & 0.742$\pm$0.002 & 1.317$\pm$0.027 & \textbf{0.423$\pm$0.001} & 0.181$\pm$0.003 & \textbf{0.622$\pm$0.005} & \textbf{0.741$\pm$0.004}\\
 & LDS & 0.424$\pm$0.005 & 0.765$\pm$0.004 & 1.230$\pm$0.030 & 0.486$\pm$0.005 & 0.176$\pm$0.003 & 0.526$\pm$0.007 & 0.664$\pm$0.006\\
 & SERA & 0.431$\pm$0.002 & \textbf{0.691$\pm$0.005} & 1.189$\pm$0.024 & 0.483$\pm$0.002 & 0.138$\pm$0.003 & 0.535$\pm$0.002 & 0.691$\pm$0.003\\
 & Balanced MSE & 0.384$\pm$0.002 & 0.707$\pm$0.007 & 1.286$\pm$0.030 & 0.447$\pm$0.002 & 0.150$\pm$0.007 & 0.589$\pm$0.005 & 0.724$\pm$0.005\\
 & RSER & 0.420$\pm$0.004 & 0.700$\pm$0.004 & \textbf{1.184$\pm$0.036} & 0.474$\pm$0.003 & \textbf{0.132$\pm$0.003} & 0.549$\pm$0.006 & 0.693$\pm$0.005\\
\midrule
\multirow{5}{*}{wong2018}
 & MSE & \textbf{0.395$\pm$0.004} & 0.960$\pm$0.016 & 1.446$\pm$0.031 & \textbf{0.559$\pm$0.006} & 0.564$\pm$0.007 & \textbf{0.186$\pm$0.015} & 0.394$\pm$0.007\\
 & LDS & 0.506$\pm$0.010 & 0.915$\pm$0.021 & 1.334$\pm$0.023 & 0.626$\pm$0.005 & 0.514$\pm$0.014 & 0.112$\pm$0.010 & 0.376$\pm$0.006\\
 & SERA & 0.492$\pm$0.002 & 0.963$\pm$0.009 & 1.328$\pm$0.020 & 0.629$\pm$0.002 & 0.489$\pm$0.007 & 0.058$\pm$0.017 & 0.377$\pm$0.002\\
 & Balanced MSE & 0.462$\pm$0.008 & \textbf{0.909$\pm$0.014} & 1.383$\pm$0.022 & 0.595$\pm$0.003 & 0.519$\pm$0.005 & 0.177$\pm$0.015 & \textbf{0.410$\pm$0.002}\\
 & RSER & 0.553$\pm$0.007 & 0.915$\pm$0.017 & \textbf{1.313$\pm$0.025} & 0.659$\pm$0.007 & \textbf{0.477$\pm$0.005} & 0.045$\pm$0.019 & 0.374$\pm$0.010\\
\midrule
\multirow{5}{*}{galardini2019}
 & MSE & \textbf{0.434$\pm$0.002} & 0.973$\pm$0.018 & 1.885$\pm$0.047 & \textbf{0.519$\pm$0.002} & 0.338$\pm$0.001 & \textbf{0.406$\pm$0.009} & \textbf{0.558$\pm$0.003}\\
 & LDS & 0.516$\pm$0.003 & 1.012$\pm$0.014 & 1.837$\pm$0.036 & 0.594$\pm$0.005 & 0.358$\pm$0.004 & 0.282$\pm$0.005 & 0.463$\pm$0.003\\
 & SERA & 0.524$\pm$0.003 & 0.948$\pm$0.018 & 1.802$\pm$0.030 & 0.596$\pm$0.003 & 0.315$\pm$0.007 & 0.273$\pm$0.007 & 0.492$\pm$0.004\\
 & Balanced MSE & 0.472$\pm$0.003 & 0.943$\pm$0.010 & 1.853$\pm$0.045 & 0.550$\pm$0.004 & 0.300$\pm$0.007 & 0.364$\pm$0.008 & 0.547$\pm$0.003\\
 & RSER & 0.528$\pm$0.002 & \textbf{0.932$\pm$0.010} & \textbf{1.715$\pm$0.027} & 0.595$\pm$0.000 & \textbf{0.300$\pm$0.008} & 0.281$\pm$0.014 & 0.494$\pm$0.005\\
\midrule
\multirow{5}{*}{daviskaplan2004}
 & MSE & \textbf{0.438$\pm$0.004} & 0.566$\pm$0.015 & 0.653$\pm$0.073 & \textbf{0.450$\pm$0.004} & 0.134$\pm$0.010 & \textbf{0.603$\pm$0.005} & \textbf{0.651$\pm$0.004}\\
 & LDS & 0.464$\pm$0.003 & 0.533$\pm$0.009 & 0.650$\pm$0.056 & 0.471$\pm$0.003 & 0.116$\pm$0.009 & 0.574$\pm$0.004 & 0.634$\pm$0.003\\
 & SERA & 0.568$\pm$0.002 & 0.572$\pm$0.008 & 0.674$\pm$0.079 & 0.570$\pm$0.002 & 0.116$\pm$0.010 & 0.390$\pm$0.004 & 0.571$\pm$0.003\\
 & Balanced MSE & 0.467$\pm$0.006 & 0.567$\pm$0.014 & 0.646$\pm$0.062 & 0.476$\pm$0.007 & 0.109$\pm$0.018 & 0.573$\pm$0.009 & 0.639$\pm$0.013\\
 & RSER & 0.525$\pm$0.004 & \textbf{0.511$\pm$0.005} & \textbf{0.587$\pm$0.079} & 0.525$\pm$0.004 & \textbf{0.101$\pm$0.010} & 0.482$\pm$0.005 & 0.583$\pm$0.003\\
\midrule
\multirow{5}{*}{brown2006}
 & MSE & \textbf{0.484$\pm$0.004} & 1.201$\pm$0.020 & 2.246$\pm$0.040 & \textbf{0.618$\pm$0.006} & 0.574$\pm$0.013 & \textbf{0.166$\pm$0.008} & 0.321$\pm$0.005\\
 & LDS & 0.553$\pm$0.006 & 1.226$\pm$0.013 & 2.235$\pm$0.030 & 0.678$\pm$0.004 & 0.585$\pm$0.010 & 0.050$\pm$0.011 & 0.258$\pm$0.003\\
 & SERA & 0.585$\pm$0.004 & 1.210$\pm$0.023 & 2.264$\pm$0.064 & 0.706$\pm$0.002 & 0.592$\pm$0.024 & -0.011$\pm$0.018 & 0.270$\pm$0.010\\
 & Balanced MSE & 0.533$\pm$0.005 & \textbf{1.169$\pm$0.010} & 2.209$\pm$0.024 & 0.655$\pm$0.004 & 0.541$\pm$0.009 & 0.100$\pm$0.015 & \textbf{0.322$\pm$0.009}\\
 & RSER & 0.567$\pm$0.005 & 1.221$\pm$0.018 & \textbf{2.146$\pm$0.032} & 0.687$\pm$0.005 & \textbf{0.531$\pm$0.006} & 0.018$\pm$0.021 & 0.293$\pm$0.005\\
\midrule
\multirow{5}{*}{berry2011}
 & MSE & \textbf{0.415$\pm$0.005} & 1.236$\pm$0.032 & 2.614$\pm$0.068 & \textbf{0.554$\pm$0.004} & 0.552$\pm$0.020 & \textbf{0.185$\pm$0.010} & 0.301$\pm$0.008\\
 & LDS & 0.485$\pm$0.004 & 1.273$\pm$0.020 & 2.636$\pm$0.059 & 0.620$\pm$0.006 & 0.568$\pm$0.009 & 0.060$\pm$0.017 & 0.252$\pm$0.009\\
 & SERA & 0.498$\pm$0.009 & 1.230$\pm$0.030 & 2.605$\pm$0.069 & 0.627$\pm$0.008 & 0.539$\pm$0.016 & 0.056$\pm$0.021 & 0.279$\pm$0.003\\
 & Balanced MSE & 0.478$\pm$0.008 & \textbf{1.204$\pm$0.026} & 2.573$\pm$0.058 & 0.606$\pm$0.008 & 0.507$\pm$0.009 & 0.110$\pm$0.013 & \textbf{0.304$\pm$0.010}\\
 & RSER & 0.477$\pm$0.010 & 1.228$\pm$0.034 & \textbf{2.485$\pm$0.062} & 0.605$\pm$0.007 & \textbf{0.495$\pm$0.016} & 0.087$\pm$0.018 & 0.292$\pm$0.006\\
\midrule
\multirow{5}{*}{leew2005}
 & MSE & \textbf{0.458$\pm$0.005} & 1.167$\pm$0.027 & 2.147$\pm$0.161 & \textbf{0.541$\pm$0.009} & 0.434$\pm$0.020 & \textbf{0.372$\pm$0.024} & 0.440$\pm$0.009\\
 & LDS & 0.506$\pm$0.011 & 1.181$\pm$0.015 & 2.081$\pm$0.127 & 0.584$\pm$0.014 & 0.452$\pm$0.015 & 0.298$\pm$0.010 & 0.379$\pm$0.020\\
 & SERA & 0.553$\pm$0.011 & 1.149$\pm$0.022 & 2.081$\pm$0.143 & 0.625$\pm$0.014 & 0.417$\pm$0.011 & 0.216$\pm$0.024 & 0.389$\pm$0.009\\
 & Balanced MSE & 0.498$\pm$0.003 & \textbf{1.098$\pm$0.037} & 2.040$\pm$0.115 & 0.571$\pm$0.005 & \textbf{0.372$\pm$0.008} & 0.322$\pm$0.025 & \textbf{0.443$\pm$0.002}\\
 & RSER & 0.550$\pm$0.012 & 1.126$\pm$0.034 & \textbf{2.012$\pm$0.135} & 0.620$\pm$0.011 & 0.400$\pm$0.010 & 0.234$\pm$0.035 & 0.384$\pm$0.007\\
\midrule
\multirow{5}{*}{guan2020}
 & MSE & \textbf{0.401$\pm$0.005} & 0.869$\pm$0.008 & 1.526$\pm$0.088 & \textbf{0.483$\pm$0.003} & 0.312$\pm$0.012 & \textbf{0.466$\pm$0.013} & 0.600$\pm$0.006\\
 & LDS & 0.434$\pm$0.002 & 0.852$\pm$0.016 & 1.462$\pm$0.100 & 0.507$\pm$0.002 & 0.289$\pm$0.009 & 0.421$\pm$0.015 & 0.576$\pm$0.008\\
 & SERA & 0.486$\pm$0.007 & 0.820$\pm$0.023 & 1.474$\pm$0.154 & 0.550$\pm$0.006 & 0.274$\pm$0.009 & 0.355$\pm$0.018 & 0.555$\pm$0.009\\
 & Balanced MSE & 0.437$\pm$0.006 & \textbf{0.807$\pm$0.020} & 1.425$\pm$0.102 & 0.505$\pm$0.005 & \textbf{0.255$\pm$0.010} & 0.432$\pm$0.024 & \textbf{0.603$\pm$0.014}\\
 & RSER & 0.479$\pm$0.014 & 0.831$\pm$0.035 & \textbf{1.417$\pm$0.125} & 0.545$\pm$0.010 & 0.280$\pm$0.029 & 0.363$\pm$0.019 & 0.548$\pm$0.011\\
\bottomrule
\end{tabular}%
}
\end{table*}

\begin{table*}[t]
\centering
\caption{Per-dataset component ablation, MLP backbone, underlying the main
paper's Table 2: absolute regional MAE (natural scale); NID and $R^2$ are
dimensionless. Mean $\pm$ SD over five seeds throughout.
Bold marks the best value in each column within each dataset.}
\label{tab:complete_ablations_per_dataset}
\tiny
\setlength{\tabcolsep}{3pt}
\renewcommand{\arraystretch}{1.4}
\begin{tabular}{llcccccc}
\toprule
Dataset & Variant & Many MAE & Medium MAE & Few MAE & Overall MAE & NID & $R^2$\\
\midrule
\multirow{6}{*}{vieitez2021}
 & MSE & \textbf{0.429$\pm$0.001} & 1.008$\pm$0.012 & 1.934$\pm$0.035 & \textbf{0.514$\pm$0.001} & 0.332$\pm$0.003 & \textbf{0.433$\pm$0.004}\\
 & Error-only & 0.481$\pm$0.003 & 1.001$\pm$0.008 & 1.824$\pm$0.040 & 0.556$\pm$0.003 & 0.318$\pm$0.004 & 0.363$\pm$0.008\\
 & Response-space only & 0.591$\pm$0.002 & 0.977$\pm$0.009 & 1.755$\pm$0.032 & 0.650$\pm$0.002 & 0.304$\pm$0.003 & 0.186$\pm$0.009\\
 & Static RSER & 0.728$\pm$0.007 & 0.989$\pm$0.009 & \textbf{1.656$\pm$0.036} & 0.771$\pm$0.005 & 0.298$\pm$0.005 & -0.101$\pm$0.018\\
 & Unsmoothed RSER & 0.576$\pm$0.002 & 0.972$\pm$0.014 & 1.738$\pm$0.051 & 0.636$\pm$0.002 & 0.292$\pm$0.007 & 0.218$\pm$0.009\\
 & RSER & 0.542$\pm$0.003 & \textbf{0.968$\pm$0.012} & 1.770$\pm$0.035 & 0.606$\pm$0.003 & \textbf{0.287$\pm$0.006} & 0.269$\pm$0.007\\
\midrule
\multirow{6}{*}{parsons2006}
 & MSE & \textbf{0.492$\pm$0.003} & 1.218$\pm$0.008 & 2.316$\pm$0.033 & \textbf{0.608$\pm$0.002} & 0.485$\pm$0.003 & \textbf{0.230$\pm$0.010}\\
 & Error-only & 0.536$\pm$0.003 & 1.223$\pm$0.011 & 2.254$\pm$0.030 & 0.645$\pm$0.003 & 0.474$\pm$0.003 & 0.159$\pm$0.008\\
 & Response-space only & 0.667$\pm$0.004 & 1.236$\pm$0.011 & 2.212$\pm$0.022 & 0.760$\pm$0.003 & 0.467$\pm$0.005 & -0.081$\pm$0.010\\
 & Static RSER & 0.789$\pm$0.004 & 1.247$\pm$0.020 & \textbf{2.124$\pm$0.017} & 0.866$\pm$0.005 & 0.432$\pm$0.006 & -0.351$\pm$0.010\\
 & Unsmoothed RSER & 0.645$\pm$0.002 & 1.222$\pm$0.025 & 2.195$\pm$0.018 & 0.739$\pm$0.003 & 0.449$\pm$0.008 & -0.028$\pm$0.009\\
 & RSER & 0.592$\pm$0.004 & \textbf{1.191$\pm$0.014} & 2.172$\pm$0.040 & 0.688$\pm$0.004 & \textbf{0.429$\pm$0.004} & 0.075$\pm$0.012\\
\midrule
\multirow{6}{*}{ericson2008}
 & MSE & \textbf{0.351$\pm$0.001} & 0.742$\pm$0.002 & 1.317$\pm$0.027 & \textbf{0.423$\pm$0.001} & 0.181$\pm$0.003 & \textbf{0.622$\pm$0.005}\\
 & Error-only & 0.382$\pm$0.002 & 0.732$\pm$0.004 & 1.232$\pm$0.027 & 0.447$\pm$0.001 & 0.164$\pm$0.002 & 0.589$\pm$0.003\\
 & Response-space only & 0.473$\pm$0.003 & 0.711$\pm$0.004 & 1.184$\pm$0.021 & 0.521$\pm$0.002 & 0.142$\pm$0.002 & 0.472$\pm$0.003\\
 & Static RSER & 0.568$\pm$0.006 & 0.716$\pm$0.011 & \textbf{1.101$\pm$0.025} & 0.601$\pm$0.006 & \textbf{0.121$\pm$0.003} & 0.322$\pm$0.011\\
 & Unsmoothed RSER & 0.463$\pm$0.004 & 0.711$\pm$0.007 & 1.175$\pm$0.028 & 0.512$\pm$0.005 & 0.140$\pm$0.003 & 0.492$\pm$0.005\\
 & RSER & 0.420$\pm$0.004 & \textbf{0.700$\pm$0.004} & 1.184$\pm$0.036 & 0.474$\pm$0.003 & 0.132$\pm$0.003 & 0.549$\pm$0.006\\
\midrule
\multirow{6}{*}{wong2018}
 & MSE & \textbf{0.395$\pm$0.004} & 0.960$\pm$0.016 & 1.446$\pm$0.031 & \textbf{0.559$\pm$0.006} & 0.564$\pm$0.007 & \textbf{0.186$\pm$0.015}\\
 & Error-only & 0.492$\pm$0.006 & 0.925$\pm$0.017 & 1.365$\pm$0.029 & 0.619$\pm$0.003 & 0.516$\pm$0.010 & 0.133$\pm$0.006\\
 & Response-space only & 0.589$\pm$0.005 & 0.925$\pm$0.013 & 1.318$\pm$0.022 & 0.689$\pm$0.005 & 0.510$\pm$0.008 & -0.016$\pm$0.013\\
 & Static RSER & 0.545$\pm$0.030 & 0.932$\pm$0.009 & 1.418$\pm$0.016 & 0.661$\pm$0.021 & 0.571$\pm$0.009 & 0.076$\pm$0.042\\
 & Unsmoothed RSER & 0.575$\pm$0.032 & 0.940$\pm$0.015 & 1.347$\pm$0.048 & 0.683$\pm$0.023 & 0.527$\pm$0.032 & 0.010$\pm$0.052\\
 & RSER & 0.553$\pm$0.007 & \textbf{0.915$\pm$0.017} & \textbf{1.313$\pm$0.025} & 0.659$\pm$0.007 & \textbf{0.477$\pm$0.005} & 0.045$\pm$0.019\\
\midrule
\multirow{6}{*}{galardini2019}
 & MSE & \textbf{0.434$\pm$0.002} & 0.973$\pm$0.018 & 1.885$\pm$0.047 & \textbf{0.519$\pm$0.002} & 0.338$\pm$0.001 & \textbf{0.406$\pm$0.009}\\
 & Error-only & 0.465$\pm$0.003 & 0.967$\pm$0.016 & 1.829$\pm$0.036 & 0.545$\pm$0.003 & 0.329$\pm$0.008 & 0.366$\pm$0.009\\
 & Response-space only & 0.577$\pm$0.004 & 0.973$\pm$0.012 & 1.778$\pm$0.033 & 0.643$\pm$0.001 & 0.335$\pm$0.008 & 0.190$\pm$0.016\\
 & Static RSER & 0.670$\pm$0.006 & 0.961$\pm$0.021 & \textbf{1.709$\pm$0.042} & 0.722$\pm$0.007 & 0.324$\pm$0.005 & 0.014$\pm$0.024\\
 & Unsmoothed RSER & 0.542$\pm$0.002 & 0.943$\pm$0.022 & 1.778$\pm$0.024 & 0.610$\pm$0.002 & 0.316$\pm$0.005 & 0.256$\pm$0.015\\
 & RSER & 0.528$\pm$0.002 & \textbf{0.932$\pm$0.010} & 1.715$\pm$0.027 & 0.595$\pm$0.000 & \textbf{0.300$\pm$0.008} & 0.281$\pm$0.014\\
\midrule
\multirow{6}{*}{daviskaplan2004}
 & MSE & \textbf{0.438$\pm$0.004} & 0.566$\pm$0.015 & 0.653$\pm$0.073 & \textbf{0.450$\pm$0.004} & 0.134$\pm$0.010 & \textbf{0.603$\pm$0.005}\\
 & Error-only & 0.444$\pm$0.004 & 0.561$\pm$0.008 & 0.664$\pm$0.049 & 0.455$\pm$0.004 & 0.131$\pm$0.012 & 0.597$\pm$0.006\\
 & Response-space only & 0.542$\pm$0.004 & 0.537$\pm$0.004 & 0.669$\pm$0.047 & 0.543$\pm$0.004 & 0.121$\pm$0.006 & 0.447$\pm$0.006\\
 & Static RSER & 0.557$\pm$0.010 & 0.523$\pm$0.005 & 0.605$\pm$0.057 & 0.555$\pm$0.009 & \textbf{0.098$\pm$0.009} & 0.422$\pm$0.016\\
 & Unsmoothed RSER & 0.507$\pm$0.009 & 0.538$\pm$0.012 & 0.641$\pm$0.035 & 0.510$\pm$0.009 & 0.114$\pm$0.007 & 0.513$\pm$0.017\\
 & RSER & 0.525$\pm$0.004 & \textbf{0.511$\pm$0.005} & \textbf{0.587$\pm$0.079} & 0.525$\pm$0.004 & 0.101$\pm$0.010 & 0.482$\pm$0.005\\
\midrule
\multirow{6}{*}{brown2006}
 & MSE & \textbf{0.484$\pm$0.004} & 1.201$\pm$0.020 & 2.246$\pm$0.040 & \textbf{0.618$\pm$0.006} & 0.574$\pm$0.013 & \textbf{0.166$\pm$0.008}\\
 & Error-only & 0.500$\pm$0.004 & \textbf{1.197$\pm$0.011} & 2.246$\pm$0.035 & 0.631$\pm$0.005 & 0.574$\pm$0.009 & 0.141$\pm$0.011\\
 & Response-space only & 0.693$\pm$0.009 & 1.248$\pm$0.026 & 2.215$\pm$0.032 & 0.799$\pm$0.005 & 0.588$\pm$0.015 & -0.217$\pm$0.023\\
 & Static RSER & 0.564$\pm$0.010 & 1.256$\pm$0.024 & 2.292$\pm$0.052 & 0.693$\pm$0.005 & 0.599$\pm$0.019 & 0.020$\pm$0.026\\
 & Unsmoothed RSER & 0.574$\pm$0.019 & 1.243$\pm$0.029 & 2.261$\pm$0.039 & 0.699$\pm$0.014 & 0.584$\pm$0.009 & 0.009$\pm$0.028\\
 & RSER & 0.567$\pm$0.005 & 1.221$\pm$0.018 & \textbf{2.146$\pm$0.032} & 0.687$\pm$0.005 & \textbf{0.531$\pm$0.006} & 0.018$\pm$0.021\\
\midrule
\multirow{6}{*}{berry2011}
 & MSE & \textbf{0.415$\pm$0.005} & 1.236$\pm$0.032 & 2.614$\pm$0.068 & \textbf{0.554$\pm$0.004} & 0.552$\pm$0.020 & \textbf{0.185$\pm$0.010}\\
 & Error-only & 0.476$\pm$0.023 & 1.242$\pm$0.017 & 2.614$\pm$0.074 & 0.609$\pm$0.020 & 0.538$\pm$0.011 & 0.093$\pm$0.022\\
 & Response-space only & 0.580$\pm$0.007 & 1.245$\pm$0.031 & 2.638$\pm$0.079 & 0.701$\pm$0.007 & 0.556$\pm$0.014 & -0.088$\pm$0.034\\
 & Static RSER & 0.486$\pm$0.007 & 1.248$\pm$0.024 & 2.575$\pm$0.067 & 0.617$\pm$0.005 & 0.534$\pm$0.015 & 0.082$\pm$0.011\\
 & Unsmoothed RSER & 0.501$\pm$0.008 & 1.240$\pm$0.027 & 2.574$\pm$0.052 & 0.630$\pm$0.004 & 0.533$\pm$0.016 & 0.052$\pm$0.021\\
 & RSER & 0.477$\pm$0.010 & \textbf{1.228$\pm$0.034} & \textbf{2.485$\pm$0.062} & 0.605$\pm$0.007 & \textbf{0.495$\pm$0.016} & 0.087$\pm$0.018\\
\midrule
\multirow{6}{*}{leew2005}
 & MSE & \textbf{0.458$\pm$0.005} & 1.167$\pm$0.027 & 2.147$\pm$0.161 & \textbf{0.541$\pm$0.009} & 0.434$\pm$0.020 & \textbf{0.372$\pm$0.024}\\
 & Error-only & 0.477$\pm$0.006 & 1.166$\pm$0.029 & 2.112$\pm$0.135 & 0.557$\pm$0.004 & 0.433$\pm$0.012 & 0.344$\pm$0.024\\
 & Response-space only & 0.572$\pm$0.018 & 1.147$\pm$0.025 & 2.070$\pm$0.123 & 0.641$\pm$0.016 & 0.415$\pm$0.013 & 0.186$\pm$0.033\\
 & Static RSER & 0.648$\pm$0.026 & \textbf{1.114$\pm$0.031} & \textbf{1.909$\pm$0.080} & 0.707$\pm$0.027 & \textbf{0.393$\pm$0.012} & 0.048$\pm$0.069\\
 & Unsmoothed RSER & 0.584$\pm$0.044 & 1.143$\pm$0.020 & 1.985$\pm$0.151 & 0.651$\pm$0.036 & 0.413$\pm$0.016 & 0.167$\pm$0.100\\
 & RSER & 0.550$\pm$0.012 & 1.126$\pm$0.034 & 2.012$\pm$0.135 & 0.620$\pm$0.011 & 0.400$\pm$0.010 & 0.234$\pm$0.035\\
\midrule
\multirow{6}{*}{guan2020}
 & MSE & \textbf{0.401$\pm$0.005} & 0.869$\pm$0.008 & 1.526$\pm$0.088 & \textbf{0.483$\pm$0.003} & 0.312$\pm$0.012 & \textbf{0.466$\pm$0.013}\\
 & Error-only & 0.416$\pm$0.005 & 0.867$\pm$0.016 & 1.502$\pm$0.081 & 0.495$\pm$0.004 & 0.308$\pm$0.008 & 0.446$\pm$0.010\\
 & Response-space only & 0.475$\pm$0.008 & \textbf{0.824$\pm$0.021} & 1.454$\pm$0.104 & 0.541$\pm$0.006 & 0.275$\pm$0.008 & 0.372$\pm$0.008\\
 & Static RSER & 0.547$\pm$0.018 & 0.831$\pm$0.019 & \textbf{1.341$\pm$0.089} & 0.603$\pm$0.017 & \textbf{0.269$\pm$0.017} & 0.244$\pm$0.047\\
 & Unsmoothed RSER & 0.512$\pm$0.022 & 0.836$\pm$0.018 & 1.445$\pm$0.071 & 0.575$\pm$0.020 & 0.276$\pm$0.011 & 0.306$\pm$0.042\\
 & RSER & 0.479$\pm$0.014 & 0.831$\pm$0.035 & 1.417$\pm$0.125 & 0.545$\pm$0.010 & 0.280$\pm$0.029 & 0.363$\pm$0.019\\
\bottomrule
\end{tabular}
\renewcommand{\arraystretch}{1}
\end{table*}

\begin{table*}[t]
\centering
\caption{Per-dataset architecture transfer, underlying the main paper's
Table 3: RSER vs.\ MSE, AttentionPool/GAT/Hypergraph backbones. Each cell reports
mean $\pm$ SD over five seeds under ordinary MSE training, then under RSER
(MSE$\to$RSER): Few and Overall MAE are in the dataset's own natural
scale, NID is dimensionless. Bold marks the RSER value where it improves over MSE (lower
MAE or NID).}
\label{tab:crossarch_per_dataset}
\small
\setlength{\tabcolsep}{5pt}
\resizebox{\textwidth}{!}{%
\begin{tabular}{llccc}
\toprule
Dataset & Backbone & Few MAE & Overall MAE & NID\\
\midrule
\multirow{3}{*}{vieitez2021}
 & AttentionPool & 1.770$\pm$0.039$\to$\textbf{1.590$\pm$0.042} & 0.502$\pm$0.002$\to$0.622$\pm$0.005 & 0.271$\pm$0.005$\to$\textbf{0.231$\pm$0.003}\\
 & GAT & 2.863$\pm$0.026$\to$\textbf{2.458$\pm$0.052} & 0.651$\pm$0.004$\to$0.968$\pm$0.020 & 0.793$\pm$0.016$\to$0.801$\pm$0.026\\
 & Hypergraph & 3.056$\pm$0.014$\to$\textbf{2.618$\pm$0.018} & 0.672$\pm$0.006$\to$0.995$\pm$0.012 & 0.881$\pm$0.009$\to$0.924$\pm$0.036\\
\midrule
\multirow{3}{*}{parsons2006}
 & AttentionPool & 2.149$\pm$0.044$\to$\textbf{2.055$\pm$0.020} & 0.605$\pm$0.002$\to$0.721$\pm$0.003 & 0.437$\pm$0.005$\to$\textbf{0.393$\pm$0.004}\\
 & GAT & 3.057$\pm$0.021$\to$\textbf{2.849$\pm$0.156} & 0.653$\pm$0.005$\to$0.942$\pm$0.083 & 0.802$\pm$0.007$\to$0.843$\pm$0.076\\
 & Hypergraph & 3.226$\pm$0.024$\to$\textbf{2.908$\pm$0.079} & 0.664$\pm$0.003$\to$0.946$\pm$0.032 & 0.872$\pm$0.010$\to$0.943$\pm$0.049\\
\midrule
\multirow{3}{*}{ericson2008}
 & AttentionPool & 1.176$\pm$0.019$\to$\textbf{1.068$\pm$0.020} & 0.410$\pm$0.003$\to$0.493$\pm$0.005 & 0.136$\pm$0.003$\to$\textbf{0.101$\pm$0.001}\\
 & GAT & 2.334$\pm$0.036$\to$\textbf{1.815$\pm$0.097} & 0.622$\pm$0.007$\to$0.870$\pm$0.027 & 0.655$\pm$0.033$\to$\textbf{0.547$\pm$0.053}\\
 & Hypergraph & 2.851$\pm$0.052$\to$\textbf{2.364$\pm$0.050} & 0.678$\pm$0.009$\to$0.976$\pm$0.022 & 0.865$\pm$0.025$\to$\textbf{0.851$\pm$0.020}\\
\midrule
\multirow{3}{*}{wong2018}
 & AttentionPool & 1.357$\pm$0.033$\to$\textbf{1.212$\pm$0.032} & 0.542$\pm$0.004$\to$0.678$\pm$0.019 & 0.478$\pm$0.022$\to$\textbf{0.430$\pm$0.022}\\
 & GAT & 1.754$\pm$0.040$\to$1.761$\pm$0.043 & 0.611$\pm$0.014$\to$0.723$\pm$0.018 & 0.911$\pm$0.037$\to$0.950$\pm$0.012\\
 & Hypergraph & 1.819$\pm$0.040$\to$\textbf{1.770$\pm$0.020} & 0.654$\pm$0.012$\to$0.722$\pm$0.013 & 0.995$\pm$0.016$\to$\textbf{0.961$\pm$0.009}\\
\midrule
\multirow{3}{*}{galardini2019}
 & AttentionPool & 1.679$\pm$0.033$\to$\textbf{1.600$\pm$0.043} & 0.503$\pm$0.002$\to$0.587$\pm$0.005 & 0.254$\pm$0.008$\to$\textbf{0.240$\pm$0.008}\\
 & GAT & 2.815$\pm$0.025$\to$\textbf{2.342$\pm$0.071} & 0.640$\pm$0.007$\to$0.954$\pm$0.016 & 0.788$\pm$0.021$\to$\textbf{0.710$\pm$0.018}\\
 & Hypergraph & 3.061$\pm$0.063$\to$\textbf{2.569$\pm$0.061} & 0.665$\pm$0.006$\to$1.011$\pm$0.014 & 0.883$\pm$0.020$\to$0.890$\pm$0.050\\
\midrule
\multirow{3}{*}{daviskaplan2004}
 & AttentionPool & 0.563$\pm$0.056$\to$\textbf{0.512$\pm$0.054} & 0.431$\pm$0.002$\to$0.521$\pm$0.012 & 0.087$\pm$0.010$\to$\textbf{0.063$\pm$0.005}\\
 & GAT & 1.264$\pm$0.046$\to$\textbf{0.929$\pm$0.072} & 0.596$\pm$0.011$\to$0.824$\pm$0.040 & 0.558$\pm$0.061$\to$\textbf{0.324$\pm$0.011}\\
 & Hypergraph & 1.595$\pm$0.070$\to$\textbf{1.168$\pm$0.051} & 0.658$\pm$0.010$\to$0.961$\pm$0.021 & 0.939$\pm$0.021$\to$\textbf{0.583$\pm$0.056}\\
\midrule
\multirow{3}{*}{brown2006}
 & AttentionPool & 2.068$\pm$0.056$\to$\textbf{2.040$\pm$0.036} & 0.617$\pm$0.004$\to$0.716$\pm$0.012 & 0.490$\pm$0.017$\to$0.495$\pm$0.015\\
 & GAT & 2.638$\pm$0.088$\to$2.812$\pm$0.062 & 0.616$\pm$0.002$\to$0.659$\pm$0.010 & 0.817$\pm$0.014$\to$0.845$\pm$0.018\\
 & Hypergraph & 2.903$\pm$0.047$\to$\textbf{2.813$\pm$0.048} & 0.636$\pm$0.003$\to$0.683$\pm$0.008 & 0.914$\pm$0.016$\to$\textbf{0.833$\pm$0.015}\\
\midrule
\multirow{3}{*}{berry2011}
 & AttentionPool & 2.420$\pm$0.010$\to$2.481$\pm$0.120 & 0.556$\pm$0.005$\to$0.626$\pm$0.030 & 0.469$\pm$0.015$\to$0.492$\pm$0.043\\
 & GAT & 3.088$\pm$0.212$\to$3.175$\pm$0.112 & 0.561$\pm$0.016$\to$0.780$\pm$0.098 & 0.805$\pm$0.051$\to$0.859$\pm$0.034\\
 & Hypergraph & 3.412$\pm$0.055$\to$\textbf{3.168$\pm$0.096} & 0.585$\pm$0.007$\to$0.845$\pm$0.143 & 0.929$\pm$0.032$\to$\textbf{0.908$\pm$0.060}\\
\midrule
\multirow{3}{*}{leew2005}
 & AttentionPool & 1.871$\pm$0.170$\to$\textbf{1.712$\pm$0.094} & 0.530$\pm$0.004$\to$0.641$\pm$0.010 & 0.336$\pm$0.012$\to$\textbf{0.320$\pm$0.023}\\
 & GAT & 2.732$\pm$0.173$\to$\textbf{2.137$\pm$0.124} & 0.585$\pm$0.007$\to$0.865$\pm$0.020 & 0.794$\pm$0.024$\to$\textbf{0.603$\pm$0.040}\\
 & Hypergraph & 3.290$\pm$0.149$\to$\textbf{2.690$\pm$0.264} & 0.621$\pm$0.010$\to$0.914$\pm$0.092 & 0.878$\pm$0.009$\to$\textbf{0.813$\pm$0.050}\\
\midrule
\multirow{3}{*}{guan2020}
 & AttentionPool & 1.336$\pm$0.097$\to$\textbf{1.219$\pm$0.088} & 0.475$\pm$0.005$\to$0.581$\pm$0.019 & 0.241$\pm$0.013$\to$\textbf{0.214$\pm$0.025}\\
 & GAT & 2.276$\pm$0.078$\to$\textbf{1.564$\pm$0.100} & 0.589$\pm$0.011$\to$0.824$\pm$0.011 & 0.703$\pm$0.032$\to$\textbf{0.439$\pm$0.044}\\
 & Hypergraph & 2.855$\pm$0.116$\to$\textbf{2.538$\pm$0.121} & 0.649$\pm$0.012$\to$0.907$\pm$0.108 & 0.907$\pm$0.043$\to$0.986$\pm$0.052\\
\bottomrule
\end{tabular}%
}
\end{table*}

\begin{table*}[t]
\centering
\caption{Per-dataset breakdown of RSER vs.\ MSE,
by representation: absolute regional MAE (natural scale) and NID, mean
$\pm$ SD over five seeds, MSE$\to$RSER. Bold marks the RSER value where it
improves over MSE (lower MAE or NID).}
\label{tab:representation_robustness_per_dataset}
\small
\setlength{\tabcolsep}{5pt}
\resizebox{\textwidth}{!}{%
\begin{tabular}{llccc}
\toprule
Dataset & Embedding & Few MAE & Overall MAE & NID\\
\midrule
\multirow{3}{*}{vieitez2021}
 & ESM-650M & 1.934$\pm$0.035$\to$\textbf{1.770$\pm$0.035} & 0.514$\pm$0.001$\to$0.606$\pm$0.003 & 0.332$\pm$0.003$\to$\textbf{0.287$\pm$0.006}\\
 & Shorkie & 2.386$\pm$0.025$\to$\textbf{2.048$\pm$0.025} & 0.563$\pm$0.001$\to$0.812$\pm$0.005 & 0.508$\pm$0.003$\to$\textbf{0.472$\pm$0.005}\\
 & \revised{Yorzoi} & \revised{3.244$\pm$0.020$\to$\textbf{3.165$\pm$0.014}} & \revised{0.687$\pm$0.007$\to$0.718$\pm$0.001} & \revised{1.002$\pm$0.018$\to$\textbf{0.967$\pm$0.002}}\\
\midrule
\multirow{3}{*}{parsons2006}
 & ESM-650M & 2.316$\pm$0.033$\to$\textbf{2.172$\pm$0.040} & 0.608$\pm$0.002$\to$0.688$\pm$0.004 & 0.485$\pm$0.003$\to$\textbf{0.429$\pm$0.004}\\
 & Shorkie & 2.658$\pm$0.031$\to$\textbf{2.396$\pm$0.028} & 0.618$\pm$0.002$\to$0.888$\pm$0.006 & 0.609$\pm$0.005$\to$\textbf{0.557$\pm$0.008}\\
 & \revised{Yorzoi} & \revised{3.392$\pm$0.034$\to$\textbf{3.344$\pm$0.034}} & \revised{0.675$\pm$0.002$\to$0.700$\pm$0.003} & \revised{0.980$\pm$0.002$\to$\textbf{0.968$\pm$0.002}}\\
\midrule
\multirow{3}{*}{ericson2008}
 & ESM-650M & 1.317$\pm$0.027$\to$\textbf{1.184$\pm$0.036} & 0.423$\pm$0.001$\to$0.474$\pm$0.003 & 0.181$\pm$0.003$\to$\textbf{0.132$\pm$0.003}\\
 & Shorkie & 1.749$\pm$0.021$\to$\textbf{1.339$\pm$0.025} & 0.487$\pm$0.002$\to$0.653$\pm$0.007 & 0.321$\pm$0.004$\to$\textbf{0.236$\pm$0.005}\\
 & \revised{Yorzoi} & \revised{2.999$\pm$0.025$\to$\textbf{2.760$\pm$0.023}} & \revised{0.684$\pm$0.002$\to$0.880$\pm$0.009} & \revised{0.952$\pm$0.003$\to$1.019$\pm$0.014}\\
\midrule
\multirow{3}{*}{wong2018}
 & ESM-650M & 1.446$\pm$0.031$\to$\textbf{1.313$\pm$0.025} & 0.559$\pm$0.006$\to$0.659$\pm$0.007 & 0.564$\pm$0.007$\to$\textbf{0.477$\pm$0.005}\\
 & Shorkie & 1.494$\pm$0.035$\to$\textbf{1.286$\pm$0.031} & 0.543$\pm$0.004$\to$0.783$\pm$0.008 & 0.610$\pm$0.015$\to$\textbf{0.547$\pm$0.008}\\
 & \revised{Yorzoi} & \revised{1.865$\pm$0.031$\to$\textbf{1.753$\pm$0.026}} & \revised{0.644$\pm$0.004$\to$0.764$\pm$0.008} & \revised{1.057$\pm$0.006$\to$\textbf{0.968$\pm$0.008}}\\
\midrule
\multirow{3}{*}{galardini2019}
 & ESM-650M & 1.885$\pm$0.047$\to$\textbf{1.715$\pm$0.027} & 0.519$\pm$0.002$\to$0.595$\pm$0.000 & 0.338$\pm$0.001$\to$\textbf{0.300$\pm$0.008}\\
 & Shorkie & 2.271$\pm$0.022$\to$\textbf{2.010$\pm$0.043} & 0.558$\pm$0.003$\to$0.774$\pm$0.003 & 0.479$\pm$0.003$\to$\textbf{0.445$\pm$0.005}\\
 & \revised{Yorzoi} & \revised{3.266$\pm$0.045$\to$\textbf{3.159$\pm$0.037}} & \revised{0.677$\pm$0.009$\to$0.710$\pm$0.005} & \revised{1.017$\pm$0.014$\to$\textbf{0.970$\pm$0.005}}\\
\midrule
\multirow{3}{*}{daviskaplan2004}
 & ESM-650M & 0.653$\pm$0.073$\to$\textbf{0.587$\pm$0.079} & 0.450$\pm$0.004$\to$0.525$\pm$0.004 & 0.134$\pm$0.010$\to$\textbf{0.101$\pm$0.010}\\
 & Shorkie & 0.831$\pm$0.087$\to$\textbf{0.670$\pm$0.075} & 0.479$\pm$0.002$\to$0.623$\pm$0.005 & 0.218$\pm$0.014$\to$\textbf{0.158$\pm$0.018}\\
 & \revised{Yorzoi} & \revised{1.785$\pm$0.065$\to$\textbf{1.521$\pm$0.109}} & \revised{0.681$\pm$0.002$\to$0.873$\pm$0.072} & \revised{1.231$\pm$0.014$\to$\textbf{0.972$\pm$0.054}}\\
\midrule
\multirow{3}{*}{brown2006}
 & ESM-650M & 2.246$\pm$0.040$\to$\textbf{2.146$\pm$0.032} & 0.618$\pm$0.006$\to$0.687$\pm$0.005 & 0.574$\pm$0.013$\to$\textbf{0.531$\pm$0.006}\\
 & Shorkie & 2.385$\pm$0.052$\to$2.524$\pm$0.292 & 0.617$\pm$0.003$\to$0.795$\pm$0.104 & 0.654$\pm$0.010$\to$0.713$\pm$0.106\\
 & \revised{Yorzoi} & \revised{3.194$\pm$0.061$\to$\textbf{3.149$\pm$0.058}} & \revised{0.650$\pm$0.004$\to$0.676$\pm$0.006} & \revised{1.057$\pm$0.006$\to$\textbf{1.014$\pm$0.008}}\\
\midrule
\multirow{3}{*}{berry2011}
 & ESM-650M & 2.614$\pm$0.068$\to$\textbf{2.485$\pm$0.062} & 0.554$\pm$0.004$\to$0.605$\pm$0.007 & 0.552$\pm$0.020$\to$\textbf{0.495$\pm$0.016}\\
 & Shorkie & 2.700$\pm$0.067$\to$\textbf{2.586$\pm$0.073} & 0.557$\pm$0.003$\to$0.808$\pm$0.018 & 0.625$\pm$0.026$\to$\textbf{0.599$\pm$0.027}\\
 & \revised{Yorzoi} & \revised{3.560$\pm$0.083$\to$\textbf{3.460$\pm$0.079}} & \revised{0.591$\pm$0.004$\to$0.670$\pm$0.004} & \revised{1.040$\pm$0.008$\to$\textbf{0.977$\pm$0.007}}\\
\midrule
\multirow{3}{*}{leew2005}
 & ESM-650M & 2.147$\pm$0.161$\to$\textbf{2.012$\pm$0.135} & 0.541$\pm$0.009$\to$0.620$\pm$0.011 & 0.434$\pm$0.020$\to$\textbf{0.400$\pm$0.010}\\
 & Shorkie & 2.172$\pm$0.099$\to$\textbf{1.934$\pm$0.122} & 0.542$\pm$0.004$\to$0.736$\pm$0.031 & 0.511$\pm$0.017$\to$\textbf{0.459$\pm$0.019}\\
 & \revised{Yorzoi} & \revised{3.606$\pm$0.272$\to$\textbf{3.382$\pm$0.128}} & \revised{0.622$\pm$0.008$\to$0.796$\pm$0.267} & \revised{0.946$\pm$0.016$\to$1.088$\pm$0.342}\\
\midrule
\multirow{3}{*}{guan2020}
 & ESM-650M & 1.526$\pm$0.088$\to$\textbf{1.417$\pm$0.125} & 0.483$\pm$0.003$\to$0.545$\pm$0.010 & 0.312$\pm$0.012$\to$\textbf{0.280$\pm$0.029}\\
 & Shorkie & 1.468$\pm$0.070$\to$\textbf{1.317$\pm$0.045} & 0.481$\pm$0.004$\to$0.585$\pm$0.002 & 0.337$\pm$0.014$\to$\textbf{0.287$\pm$0.010}\\
 & \revised{Yorzoi} & \revised{2.821$\pm$0.143$\to$\textbf{2.701$\pm$0.068}} & \revised{0.638$\pm$0.009$\to$0.785$\pm$0.149} & \revised{0.923$\pm$0.007$\to$1.000$\pm$0.142}\\
\bottomrule
\end{tabular}%
}
\end{table*}

\end{document}